%% file: main.tex
\documentclass[10pt,twocolumn,letterpaper]{article}

\usepackage[pagenumbers]{cvpr} % To force page numbers, e.g. for an arXiv version

\input{preamble}

\definecolor{cvprblue}{rgb}{0.21,0.49,0.74}
\usepackage[pagebackref,breaklinks,colorlinks,allcolors=cvprblue]{hyperref}
\usepackage{multirow}
\usepackage{booktabs}

\usepackage{makecell}
\usepackage{mathrsfs}
\usepackage{hyperref}

\newcommand{\ctxImg}{\mathbf{x}_c} % Context Image
\newcommand{\tgtImg}{\mathbf{x}_t} % Target Image

\newcommand{\ctxLatent}{\mathbf{z}_c} % Context Image
\newcommand{\tgtLatent}{\mathbf{z}_t} % Target Image
\newcommand{\predLatent}{\mathbf{\hat{z}}_t} % Target Image

\newcommand{\ctxEnc}{E_{\theta}} % Context Image
\newcommand{\tgtEnc}{\bar{E}_{\theta}} % Target Image
\newcommand{\predictor}{P_{\phi}} % Predictor

\newcommand{\action}{\mathbf{a}} % Conditioning Action
\newcommand{\cameraCond}{\mathbf{C}} % Camera parameter [Relative Camera Pose, Intrinsic]

\newcommand{\raymap}{R} % Raymap conversion
\newcommand{\negRaymap}{\tilde{\raymap}}
\newcommand{\negPredLatent}{\mathbf{\tilde{z}}_t}
\newcommand{\energy}{\mathcal{J}}

\usepackage[table]{xcolor} 
\definecolor{cfirst}{RGB}{198,224,180}   % soft green
\definecolor{csecond}{RGB}{255,242,204}  % soft yellow
\definecolor{cthird}{RGB}{198,219,239}   % soft blue
\usepackage{gensymb}

\def\paperID{423} % *** Enter the Paper ID here
\def\confName{3DV\xspace}
\def\confYear{2027\xspace}

\title{Pose-JEPA: Learning Pose-Grounded Representation for Latent World Models}
\author{
\href{https://kentaito321.github.io/}{\textcolor{black}{Kenta Ito}}\textsuperscript{1}
\quad
\href{https://hs-keio.github.io/}{\textcolor{black}{Hideo Saito}}\textsuperscript{1}
\quad
\href{https://masashi-hatano.github.io/}{\textcolor{black}{Masashi Hatano}}\textsuperscript{2}
\\
\textsuperscript{1}Keio University \quad
\textsuperscript{2}The University of Tokyo
\\
\url{https://kentaito321.github.io/project/pose-jepa/}
}

\begin{document}
\maketitle
\input{my_macro}        %Delete this later

\begin{abstract}
Learning-based 3D vision has made significant progress in both camera pose estimation and novel view synthesis.
While pose estimation infers the camera motion between observed views, novel view synthesis generates images from a given camera pose. 
Bridging these directions requires a representation that is both grounded in pose and predictive of unseen appearance. 
We propose Pose-JEPA, a camera-pose-conditioned latent world model that unifies relative camera pose estimation and novel view prediction. 
Given a context image and a relative 6-DoF camera pose, Pose-JEPA predicts the latent representation of the target view. 
By shaping the representation with pose-grounding objectives, the correct relative camera pose becomes identifiable through latent-space search without an explicit pose head or additional post-training. 
On WildRGB-D, Pose-JEPA achieves an AUC@30 of $87.9$, outperforming two-view geometry models. 
The predicted latent can be decoded into a target-view image and a depth map given a relative camera motion.
These results demonstrate that a single pose-grounded latent dynamics model supports both inverse camera pose estimation and forward prediction of unseen views. 
% Refer to our \href{https://kentaito321.github.io/project/pose-jepa/}{project page.}
\end{abstract}

\section{Introduction}
\label{sec:intro}

We study how to learn visual representations of a scene that remain predictable and geometrically consistent as the observer's viewpoint changes.
Given a single image, humans can imagine how a scene would appear from another viewpoint, while given two images, we can infer the camera motion between them. 
These capabilities are central to world models for planning and navigation, where an agent must reason about how actions change their states and anticipate the resulting observations.

A recent line of work~\cite{vjepa2,vjepa21,leworldmodel,causal-jepa,sub-jepa,delta-jepa} learns world models that predict states directly in latent space, most notably with the Joint Embedding Predictive Architecture (JEPA)~\cite{lecun2022}.
Rather than predicting observations through a decoder~\cite{genie, drivedreamer, pan}, JEPA predicts the representation of a \emph{target} observation from that of a \emph{context} observation.
Learning in latent space places the predictive structure in the representation itself rather than in the parameters of a pixel-level decoder, yielding representations that can support downstream tasks without fine-tuning~\cite{ijepa, vjepa}. 
These world models are typically action-conditioned to learn how latent states change under actions, encouraging the representation to capture action-relevant structure that supports searching over candidate actions in latent space to plan toward a goal state~\cite{recon-vs-jepa}.

\begin{figure}[tbp]
  \centering
  % \vspace{3em}
  \includegraphics[width=\columnwidth]{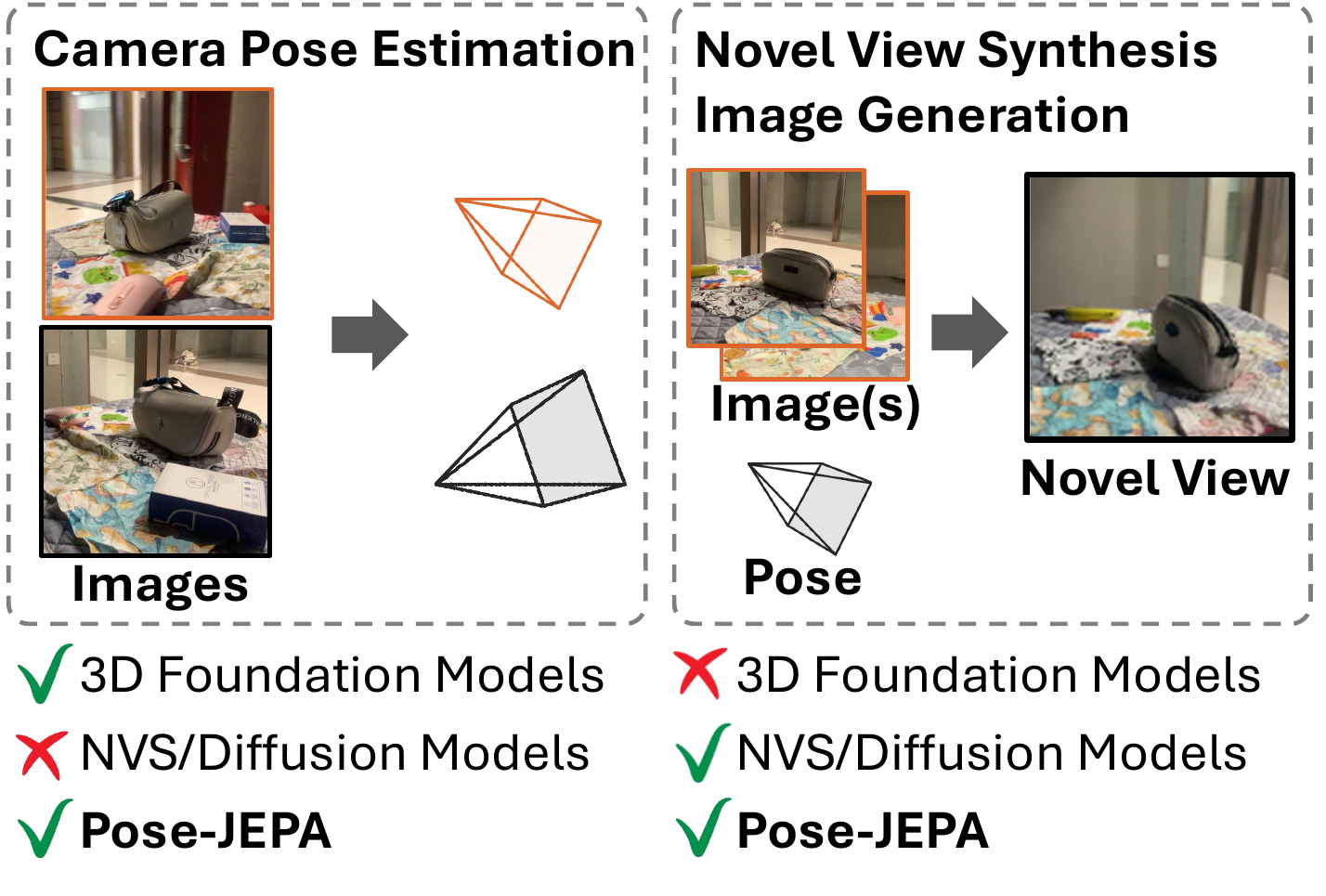}
  \caption{\textbf{Pose-JEPA} is a camera-pose-conditioned latent world model that unifies camera pose estimation and novel view prediction in a single model. It can recover the relative camera pose through latent agreement and predict the target-view latent conditioned on camera motion which can be decoded into an image \emph{and} depth map.}
  \label{fig:teaser}
\end{figure}

% Why is this task challenging?
% For 3D vision, however, the relevant action may be the camera's motion.
In 3D vision, this predictive formulation can be used to model how visual representations change with the observer's viewpoint.
Existing action-conditioned world models typically consider an agent action within a relatively fixed camera frame or restrict observer motion to a ground plane. 
Consequently, the visual change between the context and target observation is often dominated by local or object-level dynamics. 
Under 6-DoF camera motion, in contrast, the entire visual field can change, and the mapping from camera motion to appearance is governed by the scene's 3D geometry.
Predicting the latent state under camera motion therefore requires the representation to capture the 3D structure of the scene, beyond the semantic information useful for predicting local change.

% Why are conventional studies insufficient?
The relationship between camera pose and scene appearance has also been central to research on 3D scene understanding from images.
Existing methods have approached this relationship from two complementary directions.
Learning-based 3D foundation models~\cite{dust3r,mast3r,vggt,cut3r,mapanything,depthanything3,vggtomega} infer 3D structure and camera poses from observed views but do not directly predict scene appearance from an unobserved viewpoint.
Novel view synthesis methods, including feed-forward approaches~\cite{pixelsplat,latentsplat,mvsplat,lvsm,flash3d} and diffusion-based view generation~\cite{reconfusion,stable-virtual-camera,bolt3d,cat3d,navigationalworldmodel,motionctrl,terra,lyra}, generate images from a given camera pose, but do not provide a latent representation from which the pose itself could be recovered.
Bridging these two directions requires a pose-grounded representation that is both (1) grounded in pose, in the sense that the pose can be recovered from it, and (2) predictive of scene appearance from an unobserved viewpoint.

% What is proposed and solved in this study?
To this end, we introduce \textbf{Pose-JEPA}, a camera-pose-conditioned latent world model that is both grounded in pose and predictive of appearance (\cref{fig:teaser}).
Given a context image and a relative camera pose, Pose-JEPA predicts the latent representation of the corresponding target view.
Training happens entirely in the representation space by comparing the predicted and encoded target latents, with no pixel, depth, or correspondence supervision.
In addition to the JEPA prediction objective~\cite{lejepa}, we add a pose-contrastive loss and a margin against perturbed poses, shaping the latent prediction landscape so that the predicted latent agrees with the target under the correct relative camera pose.
The resulting latent supports relative camera pose estimation via latent-space search, and target view generation and depth prediction via lightweight decoders.
% Pose-JEPA can estimate relative pose directly in latent space and also generate novel view images and depth maps with a lightweight head or decoder.

% % What is the difference between the proposed and conventional methods? + Explain why the difference should be introduced.
% Because pose, unlike an agent action, is physically interpretable and invertible, it is directly compared against, optimized over, and recovered from the predicted latent representation, turning the predictor into a tool for geometric reasoning rather than merely a next-state forecaster.

In summary, our contributions are as follows:
\begin{itemize}
\item To our knowledge, we are the first to study full 6-DoF camera motion as an action within JEPA, extending latent predictive models to viewpoint changes in 3D vision.
\item We propose \textbf{Pose-JEPA}, a camera-pose-conditioned JEPA with pose-grounding objectives that enable the relative camera pose to be recovered through latent-space search, while predicting the latent representation of an unseen target view.
\item Pose-JEPA outperforms all two-view baselines on relative camera pose estimation (AUC@30 $87.9$, AUC@5 $55.5$ vs.\ $83.8$ and $31.5$ for the best two-view baseline).
\item The same latent supports competitive performance in novel view synthesis against strong regression-based and diffusion-based baselines.
\end{itemize}

\section{Related Work}
\label{sec:related_work}

\noindent \textbf{JEPA World Models.}
Visual representation learning has evolved from reconstructing masked observations~\cite{mae,videomae} toward learning directly in representation space through self- and cross-modal objectives~\cite{byol,dino,hatano2024multimodal}.
The Joint-Embedding Predictive Architecture (JEPA)~\cite{lecun2022} introduces a predictive component that learns representations by predicting a target embedding from a context embedding, with extensions to images~\cite{ijepa}, videos~\cite{vjepa,vjepa2,vjepa21}, and action-conditioned world models for planning~\cite{vjepa2,vjepa21,leworldmodel}.
Recent work has explored different ways to improve action-conditioned JEPA models, including causal disentanglement~\cite{causal-jepa}, action decoding~\cite{delta-jepa}, sub-goal decomposition~\cite{sub-jepa}, and temporal abstraction~\cite{temporal_straightening}. 
JEPA-based predictive models have also been explored for egocentric action prediction~\cite{egoagent} and UAV trajectory planning~\cite{skyjepa}.
Existing action-conditioned JEPAs primarily model changes caused by agent actions under fixed or constrained viewpoints.
Two recent works consider camera motion~\cite{navigationalworldmodel,vjepa21}, but restrict it to 3-DoF motion. 
In contrast, we treat full 6-DoF camera motion as the action, learning how the latent scene representation transforms under viewpoint changes and extending the JEPA world model framework to 3D vision.

\noindent \textbf{3D Foundation Models.}
Classical structure-from-motion~\cite {colmap} pipelines have addressed camera pose estimation and 3D reconstruction with explicit correspondences and global optimization. 
Recent pre-trained 3D foundation models~\cite{dust3r,mast3r,vggt,mapanything} directly infer camera parameters and scene geometry from sparse views. 
Following works extend this direction toward larger-scale scene reconstruction~\cite{cut3r, vggtomega}, faster pose-only inference~\cite{reloc3r}, and scene geometry through co-visibility~\cite {alligat0r}.
These methods infer pose and geometry from observed views, but do not learn a predictive latent dynamics model that specifies how the representation changes under a given camera motion.
We approach pose estimation from this latent world-model perspective, treating camera motion as an action on the latent scene representation, enabling the same model to support both relative pose estimation and novel view prediction.

\noindent \textbf{Novel View Synthesis and Image Generation.}
Novel view synthesis was traditionally addressed through per-scene optimization, including Neural Radiance Fields~\cite{nerf} and 3D Gaussian Splatting~\cite{3dgs}.
% which require multiple posed images and scene-specific optimization.
While subsequent works have improved the efficiency of per-scene optimization~\cite{instantngp,luchetti2026nef,taming3dgs}, they still rely on multiple posed images and scene-specific optimization.
Feed-forward architectures remove this cost by learning priors that can directly project in 3D and synthesize novel views~\cite{pixelsplat,latentsplat,mvsplat,lvsm,flash3d,depthsplat}.
Generative approaches instead synthesize unobserved regions from sparse views~\cite{cat3d,reconfusion} or a single image~\cite{stable-virtual-camera,bolt3d,gen3c,viewcrafter}, enabling view-dependent appearance generation.
These approaches generally use camera pose as a conditioning signal for forward image synthesis, but do not provide a latent representation from which the relative camera pose itself can be recovered.
This limits their use as predictive latent world models for reasoning about viewpoint changes.
Pose-JEPA instead learns a pose-grounded latent representation that supports both inverse camera pose estimation and forward prediction of target-view appearance and geometry, including in occluded regions.

% Method Overview
\begin{figure*}[!t]
  \centering
  \includegraphics[width=\linewidth]{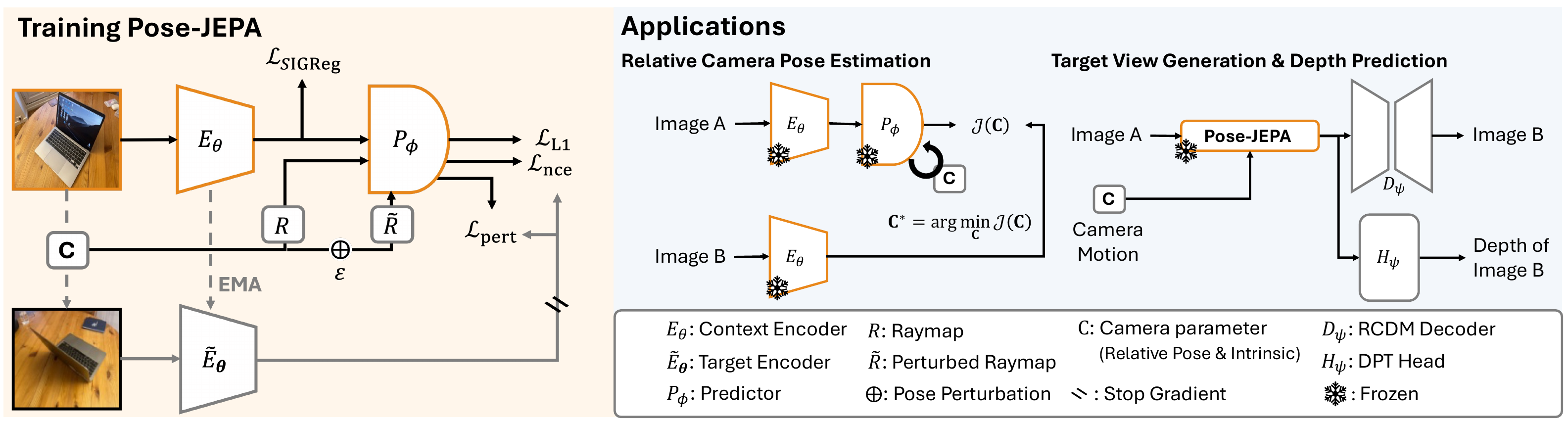}
  \caption{\textbf{Left: Overview Pose-JEPA.} The predictor $\predictor$ estimates the target-view latent from the context and a per-patch raymap $\raymap$ derived from the camera parameter $\cameraCond$. It is trained against the EMA target encoder $\tgtEnc$ with four terms in representation space. $\mathcal{L}_{\mathrm{pert}}$ requires the true pose to score below a perturbed one $\negRaymap$. \textbf{Middle: Relative Pose Estimation.} Relative camera pose is obtained via minimization of $\energy(\cameraCond)$. \textbf{Right: View Generation \& Depth Prediction.} We decode predicted latents into target-view images and depth maps. }
  \label{fig:posejepa}
\end{figure*}

\section{Pose-JEPA}
\label{sec:proposed_methods}

In this section, we first review the JEPA framework to establish the notation (\cref{sec:preliminaries}). 
We then introduce Pose-JEPA, which learns a pose-conditioned latent predictor from posed image pairs (\cref{sec:learning_posejepa}), and show how the resulting pose-grounded representation enables relative camera pose estimation through latent-space planning without any additional post-training (\cref{sec:pose_estimation}).
Finally, we describe how the same predicted target-view latent is used for target view generation and depth prediction (\cref{sec:latent_decoding}).

\subsection{Preliminaries}
\label{sec:preliminaries}
A Joint Embedding Predictive Architecture (JEPA)~\cite{ijepa,vjepa} learns representations by predicting the latent embedding of one observation from another.
Rather than reconstructing pixels, the prediction target lives in the model's own continuous latent space.

Given a context input $\ctxImg$ and a target input $\tgtImg$, a context encoder $\ctxEnc(\cdot)$ and a target encoder $\tgtEnc(\cdot)$ embed them into latent representations.
A predictor $\predictor(\cdot)$ then estimates the target embedding from the context embedding and a conditioning variable $\action$ that describes the transformation from context to target, such as a masking pattern~\cite{ijepa,vjepa} or an action~\cite{vjepa2,leworldmodel}:
\begin{equation}
\begin{aligned}
  \text{Encoder:}\quad & \ctxLatent = \ctxEnc(\ctxImg), \quad \tgtLatent = \tgtEnc(\tgtImg), \\
  \text{Predictor:}\quad & \predLatent = \predictor\big(\ctxLatent, \action\big).
\end{aligned}
\end{equation}

The training objective minimizes the distance between the predicted and true target embeddings:
\begin{align}
  \mathcal{L} = D\big(\predLatent, \mathrm{sg}(\tgtLatent)\big),
\end{align}
where $D(\cdot,\cdot)$ is a distance function and $\mathrm{sg}(\cdot)$ denotes a stop-gradient applied to the target embedding.
The target encoder $\bar{E}_{\theta}$ is updated as an exponential moving average (EMA) of the context encoder $E_{\theta}$ to prevent representational collapse.

% \subsection{Learning Pose-grounded Latent Representation}
\subsection{Learning Pose-grounded Representations}
\label{sec:learning_posejepa}

Pose-JEPA (\cref{fig:posejepa}) uses the same encoder-predictor structure as the general JEPA formulation,
\begin{equation}
\begin{aligned}
  \text{Encoder:}\quad & \ctxLatent = E_\theta(\ctxImg), \quad \tgtLatent = \bar{E}_{\theta}(\tgtImg), \\
  \text{Predictor:}\quad & \predLatent = P_\phi\big(\ctxLatent,\, \raymap(\cameraCond)\big),
\end{aligned}
\end{equation}
where $\mathbf{C}$ is the camera parameter consisting of the relative camera pose between the context and the target views and shared intrinsics,
and $\raymap(\cdot)$ is a per-patch raymap~\cite{rig3r} encoding.

Both encoders use ViT~\cite{vit} backbones, with the target encoder updated via EMA from the context encoder.
The predictor follows the encoder's shape and maps the context tokens, together with the pose conditioning, to the target tokens. 
The camera parameter $\cameraCond$ is injected at every predictor block through AdaLN-Zero~\cite{dit} modulation.

% \noindent \textbf{Training objective.}
\noindent\textbf{Latent Representation.}
% Our objective is to learn a pose-grounded representation that can retrieve the relative pose between two frames and predict the target view from a relative pose in latent space.
% The base term is the prediction loss, which computes the error between the predicted and target embeddings,
We train the model to predict the target representation using the latent prediction loss
\begin{equation}
  \label{eq:l1}
  \mathcal{L}_{\mathrm{L}_{1}} = \mathrm{mean}(\lVert\predLatent-\tgtLatent\rVert_1).
\end{equation}
This objective trains the encoder and predictor such that the target representation can be predicted from the context representation and camera motion.

However, $\mathcal{L}_{\mathrm{L}_{1}}$ alone can cause the representation to drift toward collapsed or insufficiently informative features.
To prevent this, we add a SIGReg~\cite{lejepa,leworldmodel} regularizer to force the latent embeddings to follow a Gaussian distribution,
\begin{equation}
    \label{eq:SIGReg}
    \mathcal{L}_{\mathrm{SIGReg}} = \frac{1}{PM}\sum_{p=1}^{P}\sum_{m=1}^{M}
    T\!\big(\mathbf{Z}_p\mathbf{u}^{(m)}\big),
\end{equation}
where $\mathbf{Z}_p \in \mathbb{R}^{B \times d}$ collects the embeddings at patch $p$ over the batch, $\mathbf{u}^{(m)} \in \mathbb{S}^{d-1}$ are $M$ random unit-norm directions, and $T(\cdot)$ is the univariate Epps--Pulley~\cite{epp-pulley} statistic measuring the deviation of a one-dimensional sample from a standard normal.

\noindent\textbf{Pose Grounding.}
$\mathcal{L}_{\mathrm{L}_{1}}$ and $\mathcal{L}_{\mathrm{SIGReg}}$ learn a useful view-specific representation, but do not by themselves enforce a pose-retrievable landscape.  
We introduce two additional objectives that explicitly ground the latent dynamics in camera pose.

The first is a pose-weighted contrastive loss $\mathcal{L}_{\mathrm{nce}}$ over the batch, following PoseContrast~\cite{posecontrast}.
This term incentivizes the predictor to agree with its target representation while distinguishing targets associated with different camera rotations,
\begin{equation}
  \label{eq:pose-nce}
  \mathcal{L}_{\mathrm{nce}} = \mathrm{mean}_i\left[-\log\frac{\exp(s_{ii}/\tau)}
    {\sum_j w_{ij}\exp(s_{ij}/\tau)}\right],
\end{equation}
where $s_{ij}$ is the token-averaged cosine similarity between prediction $i$ and target $j$, $\tau$ is a temperature, and $w_{ij}$ is the geodesic angle between the relative rotations of pairs $i$ and $j$, with $w_{ii}=1$.
% so the positive enters the denominator as in standard InfoNCE~\cite{infonce}.
We weigh by rotation alone because rotation angles are directly comparable across scenes, whereas translation magnitudes carry each scene's scale.
This term organizes the representation space so that predictions associated with different camera rotations remain distinguishable.

The second is a perturbation loss, $\mathcal{L}_{\mathrm{pert}}$, that directly penalizes pose ambiguity.
We sample a pose perturbation $\Delta\mathbf{C}$ and construct an incorrect raymap $\negRaymap$ and prediction $\negPredLatent$.
This enforces the target error to be higher than that of the true-pose prediction by a margin $\gamma$,
\begin{equation}
  \label{eq:negpose}
  \mathcal{L}_{\mathrm{pert}} = \mathrm{mean}\big[\mathrm{relu}\big(\gamma + \mathcal{L}_{\mathrm{L}_{1}}(\predLatent, \tgtLatent) - \mathcal{L}_{\mathrm{L}_{1}}(\negPredLatent, \tgtLatent)\big)\big], \\
\end{equation}

The complete Pose-JEPA training objective is the weighted sum of the four terms,
\begin{equation}
  \label{eq:full_loss}
  \mathcal{L} = \mathcal{L}_{\mathrm{L}_{1}}
    + \lambda_{\mathrm{SIGReg}}\,\mathcal{L}_{\mathrm{SIGReg}}
    + \lambda_{\mathrm{nce}}\,\mathcal{L}_{\mathrm{nce}}
    + \lambda_{\mathrm{pert}}\,\mathcal{L}_{\mathrm{pert}}.
\end{equation}

\subsection{Relative Pose Estimation via Latent Planning}
\label{sec:pose_estimation}
We recover the relative camera pose \emph{without additional post-training} by inverting the learned latent dynamics through latent-space planning (\cref{fig:posejepa}).
Each candidate $\cameraCond$ consists of a translation and a rotation with fixed camera intrinsics.
We encode $\cameraCond$ into a candidate raymap $\raymap(\cameraCond)$, exactly as during training, and score it using the prediction error as an energy function:
\begin{equation}
  \energy(\cameraCond) = \left\lVert \predictor \left(\ctxLatent, \raymap(\cameraCond)\right) - \tgtLatent \right\rVert_1.
\end{equation}
The estimated pose is the one that minimizes this energy,
$\cameraCond^* = \argmin_{\cameraCond} \energy(\cameraCond)$.
No ground-truth pose or correspondences are needed at test time, and only forward passes through the frozen encoder and predictor are needed.

We optimize $\energy(\cameraCond)$ using the Cross-Entropy Method (CEM)~\cite{cem}, following the planning strategy of VJEPA2-AC~\cite{vjepa2,vjepa21}.
At each iteration, CEM samples candidate relative camera poses from a Gaussian proposal, evaluates their energies, retains the lowest-energy elites, and updates the proposal distribution from these elites.
We use a momentum schedule that transitions from broad exploration to local refinement. 

\subsection{Latent Decoding}
\label{sec:latent_decoding}
The predicted target-view latent can also support downstream tasks through task-specific decoders (\cref{fig:posejepa}).
For target view generation, we train an RCDM~\cite{rcdm} decoder on top of Pose-JEPA to generate the target image. 
For depth prediction, we train a DPT~\cite{dpt} head to estimate the target-view depth map.
Importantly, both operate on the predicted target-view latent and therefore do not require the target image at inference time.
Further training details are provided in the supplementary material (\cref{sec:sup_implementation}).

\section{Experiments}
\label{sec:experiments}

In this section, we demonstrate the performance of our method in relative camera pose estimation, target view generation, and depth prediction.
We also conduct a comprehensive ablation study of our model.

\begin{table*}[!tb]
  \centering
  \caption{\textbf{Relative pose estimation.} AUC, RRA, RTA at threshold of $5\degree$, $15\degree$, $30\degree$, are reported. Median rotation error and translation direction error ($\degree$) are also reported. The top 3 results for each metric are highlighted as \colorbox{cfirst} {first}, \colorbox{csecond}{second}, and \colorbox{cthird}{third}.}
  \label{tab:pose}
  \resizebox{1.0\linewidth}{!}{
  \begin{tabular}{lcccccccccccc}
    \hline
    \multirow[b]{2}{*}{Methods} & \multicolumn{3}{c}{AUC $\uparrow$} & \multicolumn{3}{c}{RRA $\uparrow$} & \multicolumn{3}{c}{RTA $\uparrow$} & \multirow[b]{2}{*}{Med.\ rot.$\downarrow$} & \multirow[b]{2}{*}{Med.\ trans.$\downarrow$}\\
    \cmidrule(lr){2-4} \cmidrule(lr){5-7} \cmidrule(lr){8-10}
    & @5 & @15 & @30 & @5 & @15 & @30 & @5 & @15 & @30 & & \\
    \hline
    \textit{Multi-view methods}\\
    VGGT~\cite{vggt}                & \cellcolor{cfirst}$72.1$ & \cellcolor{cfirst}$89.0$ & \cellcolor{cfirst}$94.0$ & \cellcolor{cfirst}$94.5$ & \cellcolor{cfirst}$98.5$ & \cellcolor{cfirst}$99.0$ & \cellcolor{cfirst}$97.0$ & \cellcolor{cfirst}$99.0$ & \cellcolor{cfirst}$99.5$ & \cellcolor{cfirst}$1.40$ & \cellcolor{cfirst}$0.70$ \\
    MapAnything~\cite{mapanything}  & $9.6$ & $55.6$ & $76.6$ & $27.5$ & $95.0$ & \cellcolor{csecond}$98.0$ & $75.0$ & \cellcolor{csecond}$98.5$ & \cellcolor{cfirst}$99.5$ & $6.50$ & $3.20$ \\
    DepthAnything3~\cite{depthanything3} & \cellcolor{csecond}$63.3$ & \cellcolor{csecond}$83.4$ & \cellcolor{csecond}$89.9$ & \cellcolor{csecond}$87.0$ & \cellcolor{cthird}$95.5$ & \cellcolor{cthird}$96.5$ & \cellcolor{csecond}$95.5$ & \cellcolor{cthird}$97.5$ & \cellcolor{cthird}$98.5$ & \cellcolor{csecond}$1.90$ & \cellcolor{csecond}$0.90$ \\
    \hline
    \textit{Two-view methods}\\
    DUSt3R~\cite{dust3r}            & $29.9$ & $65.6$ & $78.6$ & $58.5$ & $89.5$ & $92.0$ & $84.5$ & $93.0$ & $95.0$ & $4.00$ & $2.20$ \\
    MASt3R~\cite{mast3r}            & $27.2$ & $69.9$ & $83.8$ & $55.0$ & \cellcolor{csecond}$97.0$ & \cellcolor{csecond}$98.0$ & \cellcolor{cthird}$94.0$ & \cellcolor{csecond}$98.5$ & \cellcolor{csecond}$99.0$ & $4.50$ & $2.30$ \\
    Reloc3r~\cite{reloc3r}          & $31.5$ & $66.0$ & $79.3$ & $59.5$ & $90.5$ & $93.5$ & $84.0$ & $94.5$ & $98.0$ & $4.10$ & $1.90$ \\
    \textbf{Pose-JEPA}                        & \cellcolor{cthird}$55.5$ & \cellcolor{cthird}$80.4$ & \cellcolor{cthird}$87.9$ & \cellcolor{cthird}$86.0$ & \cellcolor{cthird}$95.5$ & $96.0$ & $90.5$ & $95.5$ & \cellcolor{cthird}$98.5$ & \cellcolor{cthird}$2.07$ & \cellcolor{cthird}$1.43$ \\
    \hline
  \end{tabular}
  }
\end{table*}

\subsection{Experimental Setup}
\label{sec:experimental_setup}
\noindent \textbf{Dataset.}
We used the WildRGB-D~\cite{wildrgbd} training and evaluation scenes to train and evaluate our method's performance. 
WildRGB-D comprises $46$ common categories, $23{,}048$ sequences, and $8{,}027{,}242$ images.
The dataset includes metric-scale camera poses.

\noindent \textbf{Implementation Details.}
We initialized the context encoder with the public DUSt3R~\cite{dust3r} ViT-L/16 checkpoint and trained Pose-JEPA for $100$ epochs on $50{,}000$ image pairs with a batch size of $256$.
We set our loss weights to $\lambda_{\mathrm{SIGReg}}{=}0.1$, $\lambda_{\mathrm{nce}}{=}0.1$ with temperature of $\tau{=}0.5$, and $\lambda_{\mathrm{pert}}{=}1.0$ with margin of $\gamma{=}0.05$.
For pose estimation, CEM used $400$ samples for $30$ steps, retaining the $10$ lowest-energy elites per step.
RCDM~\cite{rcdm} and DPT~\cite{dpt} are trained on the frozen Pose-JEPA representation for target view generation and depth prediction, respectively.
Further implementation details are provided in the supplementary (\cref{sec:sup_implementation}).

\begin{figure*}[!ht]
  \centering
  \includegraphics[width=\linewidth]{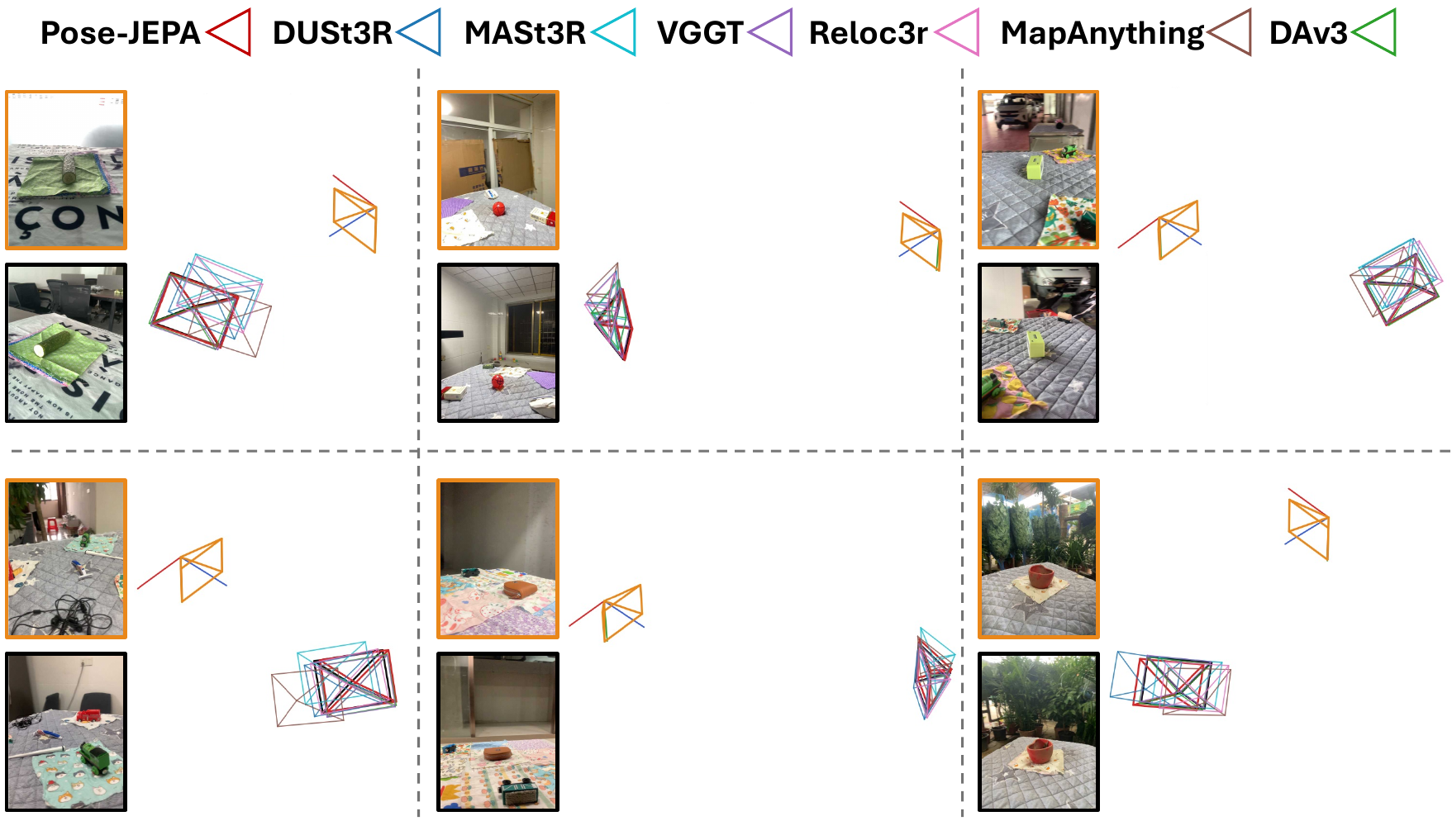}
    \setlength{\abovecaptionskip}{-15pt}
  \caption{\textbf{Qualitative result of relative camera pose estimation.} Relative camera pose of the {\setlength{\fboxsep}{1pt}\setlength{\fboxrule}{0.8pt}\color{black}\fbox{\color{black}target}} view is visualized with respect to the {\setlength{\fboxsep}{1pt}\setlength{\fboxrule}{1.0pt}\color{orange}\fbox{\color{black}context}} view as the origin. The black camera frustum denotes the {\setlength{\fboxsep}{1pt}\setlength{\fboxrule}{0.8pt}\color{black}\fbox{\color{black}ground-truth}} pose, while the red frustum denotes our {\setlength{\fboxsep}{1pt}\setlength{\fboxrule}{0.8pt}\color{red}\fbox{\color{black} Pose-JEPA}} prediction.}
  \label{fig:pose-estimation}
\end{figure*}

\noindent \textbf{Evaluation Metrics.}
Following~\cite{dust3r, vggt}, we report the Area Under the Curve (AUC), Relative Rotation/Translation Accuracy (RRA/RTA), and the median rotation and translation-direction errors for relative pose estimation.
The predicted camera poses were aligned with the ground truth by using the relative camera pose transformation.
% AUC is defined as the maximum of the relative rotation error and the translation-direction error for a given pose, and it measures the area under the accuracy curve across thresholds.
% We compared our method against six learning-based baselines. VGGT~\cite{vggt}, MapAnything~\cite{mapanything}, and DepthAnything3 (DAv3)~\cite{depthanything3} are multi-view methods trained for 3D reconstruction and camera pose estimation. 
% DUSt3R~\cite{dust3r} and MASt3R~\cite{mast3r} are two-view reconstruction models that also estimate relative camera pose. 
% Reloc3r~\cite{reloc3r} is a pose-estimation-specific method built on top of DUSt3R and trained in the two-view setting.

For target view generation, we report PSNR, SSIM~\cite{ssim} to measure pixel-level and structural fidelity, LPIPS~\cite{lpips} to measure perceptual similarity, and KID~\cite{kid} to measure the realism of the generated image distribution. 

% We conducted depth prediction on the predicted latent to verify its geometry.
Following standard depth evaluation~\cite{si-log}, we use $\delta_1$ (the percentage of pixels with $\max(\hat{d}/d, d/\hat{d}) < 1.25$), Absolute Relative Error (AbsRel), and Root Mean Squared Error (RMSE) on relative depth estimation, aligning predicted depth to ground truth via per-image median scaling.
We also report Scale-Invariant Logarithmic (SILog) error~\cite{si-log}, which requires no scale alignment.
% We compared against the same 3D reconstruction models used in the relative camera pose evaluation, excluding Reloc3r, since it can only output camera poses, not geometry such as depth and point maps.
% Since the reconstruction baselines can only predict depth within the input image field, we compare them as monocular depth estimators on the target image.

\noindent \textbf{Baseline Methods.}
For pose estimation and depth prediction, we compared our method against six learning-based baselines across two settings. 
VGGT~\cite{vggt}, MapAnything~\cite{mapanything}, and DepthAnything3 (DAv3)~\cite{depthanything3} are multi-view methods trained for 3D reconstruction. 
DUSt3R~\cite{dust3r} and MASt3R~\cite{mast3r} are two-view reconstruction models that also estimate relative camera pose, while Reloc3r~\cite{reloc3r} is a feed-forward pose estimation method built on DUSt3R and trained in the two-view setting. 
% Reloc3r~\cite{reloc3r} is a pose-estimation-specific method built on top of DUSt3R and trained in the two-view setting.
For depth prediction, we excluded Reloc3r because it only supports relative camera pose estimation and does not predict depth.

For target view generation, we compared with regression-based models, such as LVSM~\cite{lvsm} and Flash3D~\cite{flash3d}, and recent diffusion-based image generation models, such as ViewCrafter~\cite{viewcrafter} and SEVA~\cite{stable-virtual-camera}.

\subsection{Main Results}
\label{sec:comparison}

\label{sec:pose-results}
\noindent \textbf{Two-View Pose Estimation.}
In \cref{tab:pose}, we evaluated how precisely the relative camera pose can be recovered from the representation itself, purely through latent-space search.
The two-view baselines recovered the coarse pose ($78.6$--$83.8$ AUC@30) but lost precision at tight thresholds ($27.2$--$31.5$ AUC@5 with median rotation error at $4\degree$).
This is because DUSt3R~\cite{dust3r} and MASt3R~\cite{mast3r} obtained the pose from point map regression and inherited their error, while Reloc3r~\cite{reloc3r} regressed it directly from a pose head, without an intermediate 3D representation.
Multi-view models trained with a dedicated head for geometry supervision were the strongest overall, with VGGT~\cite{vggt} at $94.0$ and DepthAnything3~\cite{depthanything3} at $89.9$ AUC@30.
However, MapAnything~\cite{mapanything} struggled with tighter thresholds ($9.6$ AUC@5), likely reflecting its design as a general-purpose reconstructor that favors global point map consistency.
Pose-JEPA reached 87.9 AUC@30 and 55.5 AUC@5 with a 2.07° median rotation error, outperforming the evaluated two-view baselines without using an explicit pose head or geometric decoder.
% Among two-view methods, it achieved competitive performance and outperformed the baselines on AUC metrics.
% Its inference time is notably slower as Pose-JEPA works on an analysis-by-synthesis basis.
Qualitatively, \cref{fig:pose-estimation} shows that the predicted camera pose is close to the ground-truth pose and comparable to the state-of-the-art methods. 
These results indicate that the latent space is pose-grounded, enabling the relative camera pose to be identifiable from the representation alone.

\begin{figure*}[tb]
  \centering
  \includegraphics[width=\textwidth]{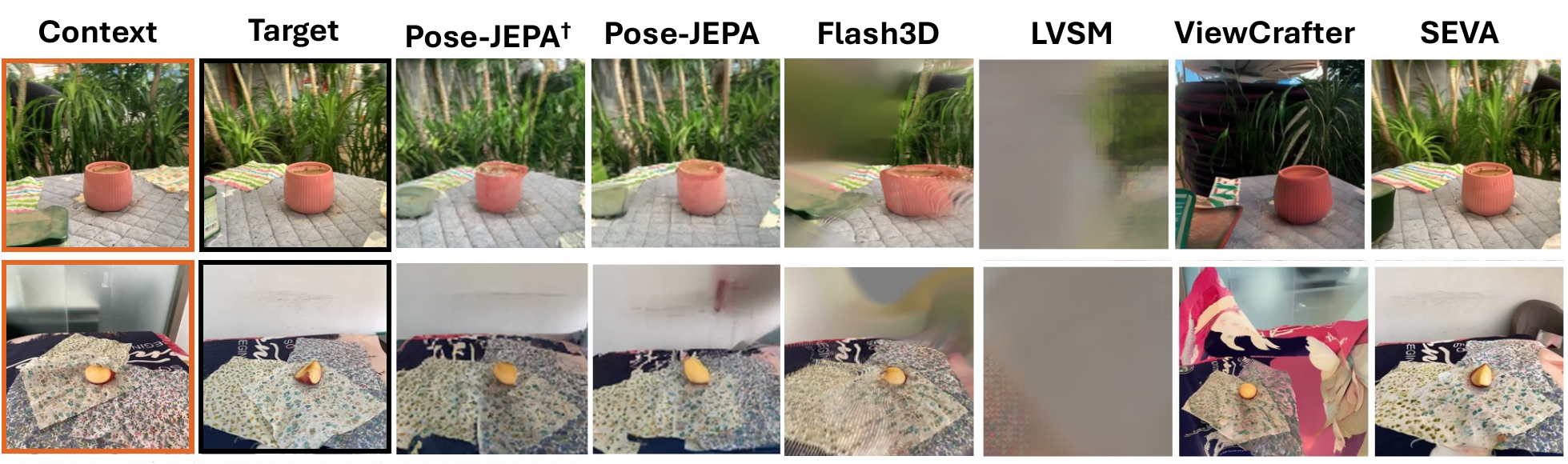}
  \caption{\textbf{Target view generation.} Pose-JEPA decodes its predicted latent into an image of the unobserved target view, and Pose-JEPA$^{\dag}$ additionally conditions on the covisible context pixels to generate the target image.}
  \label{fig:image-gen}
\end{figure*}

\begin{figure*}[!tb]
    \centering
    \includegraphics[width=\textwidth]{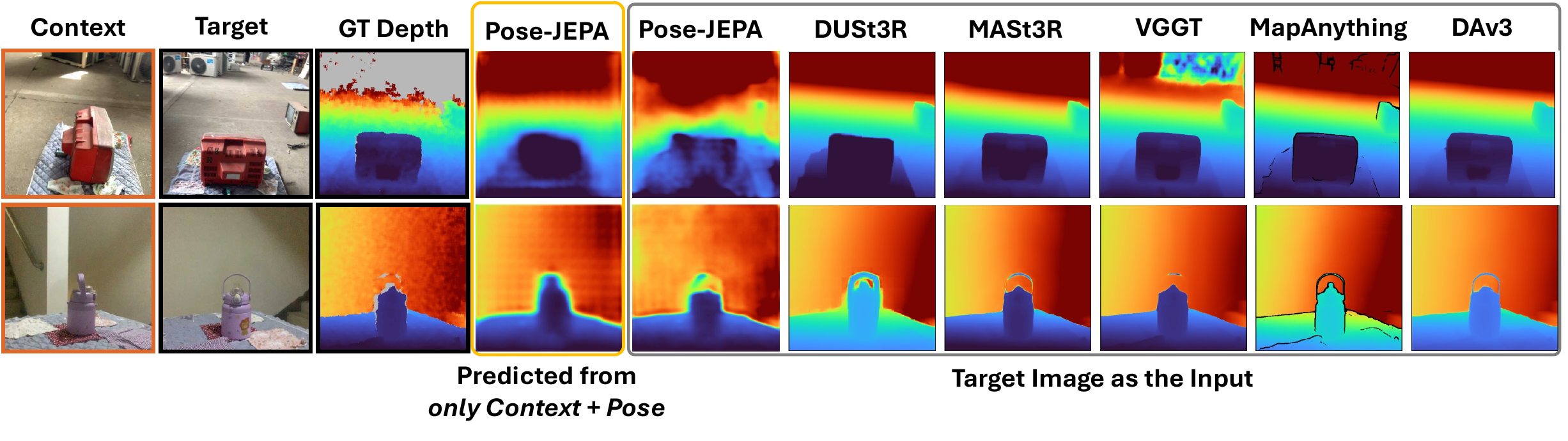}
    \setlength{\abovecaptionskip}{-15pt}
    \caption{\textbf{Target-view depth prediction.} Pose-JEPA can predict the target-view depth map from a context image and a relative camera pose. While not as detailed as the depth maps predicted from the target image itself, the Pose-JEPA predictor holds the overall shape and geometry of the scene. }
    \label{fig:depth-viz}
\end{figure*}

\label{sec:image_generation}
\noindent \textbf{Target View Generation.}
\cref{tab:image_gen} and \cref{fig:image-gen} report the quality of the target-view generation. Pose-JEPA was conditioned on the predicted latent while Pose-JEPA$^{\dag}$ was additionally conditioned on warped context pixels via predicted depth.
The regression-based methods were weakest, LVSM~\cite{lvsm} at $0.710$ LPIPS and Flash3D~\cite{flash3d} at $0.577$, as they could only re-render content already visible in the context view.
ViewCrafter~\cite{viewcrafter} generated plausible texture but drifted geometrically, giving the lowest PSNR at $10.93$.
SEVA~\cite{stable-virtual-camera} led in image realism by an order of magnitude ($0.0021$ vs.\ $0.0263$ KID), by being a multi-view diffusion model trained at scale for target view generation.
Pose-JEPA$^{\dag}$ trailed behind SEVA on PSNR, LPIPS, and KID ($14.23$, $0.416$, $0.0263$), outperforming all regression-based methods and ViewCrafter on these metrics, while Pose-JEPA alone ($13.70$ PSNR, $0.440$ LPIPS, $0.345$ KID) already ranked third from the predicted latent without any observed pixels.
% The results indicate that the predicted latent was predictive of unseen appearance, and complementary to the context pixels actually observed.
Despite not being specifically designed for image generation, Pose-JEPA achieves competitive performance against task-specific novel view synthesis methods, demonstrating that its predicted latent captures meaningful information about scene appearance from unseen viewpoints.

\label{sec:depth-results}
\noindent \textbf{{Depth Prediction.}}
We evaluated the depth prediction capability from the representation of Pose-JEPA in \cref{tab:depth-estimation}. 
Given the target image, MapAnything~\cite{mapanything} and DUSt3R~\cite{dust3r} were weakest at $62.8$ and $65.3$ $\delta_1$, followed by DepthAnything3~\cite{depthanything3} at $71.1$. VGGT~\cite{vggt} and MASt3R~\cite{mast3r} were far stronger at $98.4$ and $93.7$, both trained with dense depth supervision.
Despite the Pose-JEPA representation not receiving depth supervision during Pose-JEPA training, it reached $84.2$ $\delta_1$ at $0.128$ AbsRel.
More importantly, Pose-JEPA was capable of predicting full target-view depth from a context image and a relative camera pose alone, whereas the baselines require the target image by design.
In that setting, it retained $80.9$ $\delta_1$, $3.3$ points below its target-image result, and \cref{fig:depth-viz} shows that it recovered the coarse shape and layout of the scene.
This indicates that Pose-JEPA learns geometric structure useful for depth prediction, despite using no depth supervision during Pose-JEPA training.

% Run27 + 260826_rcdm_inpaint_260822_wide or 260825_rcdm_zpred_260822 
\begin{table}[t]
  \centering
  \caption{\textbf{Target view generation.} PSNR, SSIM, LPIPS, and KID are reported to evaluate the fidelity and realism of the generated target images. The top 3 results for each metric are highlighted as \colorbox{cfirst}{first}, \colorbox{csecond}{second}, and \colorbox{cthird}{third}. Pose-JEPA$^{\dag}$ additionally conditions on context pixels warped with the predicted depth, and Pose-JEPA$^{\ddag}$ uses the GT depth map for warping and is shown only as an upper-bound reference for our warping variant, and it is excluded from the ranking.}
  \label{tab:image_gen}
  \resizebox{1.0\linewidth}{!}{
  \begin{tabular}{lcccccccccc}
    \toprule
    Methods & PSNR $\uparrow$ & SSIM $\uparrow$ & LPIPS $\downarrow$ & KID $\downarrow$ \\
    \midrule
    \textit{Regression Based} \\
    Flash3D~\cite{flash3d}              & $13.23$ & \cellcolor{csecond}$0.405$ & $0.577$ & $0.0780$ \\ % 3DV 2025
    LVSM~\cite{lvsm}                    & $12.78$ & $0.377$ & $0.710$ & $0.1465$ \\ %ICLR2025
    \hline
    \textit{Diffusion-based} \\
    ViewCrafter~\cite{viewcrafter}      & $10.93$ & $0.305$ & $0.564$ & $0.0347$ \\
    SEVA~\cite{stable-virtual-camera}   & \cellcolor{cfirst}$15.04$ & \cellcolor{cfirst}$0.435$ & \cellcolor{cfirst}$0.277$ & \cellcolor{cfirst}$0.0021$ \\
    \textbf{Pose-JEPA}                  & \cellcolor{cthird}$13.70$ & $0.339$ & \cellcolor{cthird}$0.440$ & \cellcolor{cthird}$0.0345$ \\
    \textbf{Pose-JEPA}$^{\dag}$           & \cellcolor{csecond}$14.23$ & \cellcolor{cthird}$0.380$ & \cellcolor{csecond}$0.416$ & \cellcolor{csecond}$0.0263$ \\ % Predicted Depth Warp
     \rowcolor{gray!20} {Pose-JEPA}$^{\ddag}$           & $15.25$ & $0.448$ & $0.381$ & $0.0256$ \\ % GT Depth warp
    \bottomrule
    \end{tabular}
    }
\end{table}

\begin{table}[!tb]
  \centering
  \caption{\textbf{Target-view depth prediction accuracy.} We report target-view depth accuracy using $\delta_1$, AbsRel, SILog, and RMSE under two input settings: using the target image as input, and using only the context image with the relative camera pose. Pose-JEPA can infer target-view geometry without directly observing the target image. The top 3 results for each metric are highlighted as \colorbox{cfirst}{first},
  \colorbox{csecond}{second}, and \colorbox{cthird}{third}.}
  \label{tab:depth-estimation}
  \resizebox{1.0\linewidth}{!}{
  \begin{tabular}{lccccc}
    \toprule
    Methods & $\delta_1\uparrow$ & AbsRel$\downarrow$ & SILog$\downarrow$ & RMSE$\downarrow$ \\
    \midrule
    \textit{Target as Input}\\
    DUSt3R~\cite{dust3r}                   & $65.3$ & $0.296$ & $35.6$ & $0.585$ \\
    MASt3R~\cite{mast3r}                   & \cellcolor{csecond}$93.7$ & \cellcolor{csecond}$0.079$ & \cellcolor{csecond}$11.2$ & \cellcolor{csecond}$0.217$ \\
    VGGT~\cite{vggt}                       & \cellcolor{cfirst}$98.4$ & \cellcolor{cfirst}$0.026$ & \cellcolor{cfirst}$6.1$ & \cellcolor{cfirst}$0.113$ \\
    MapAnything~\cite{mapanything}         & $62.8$ & $0.281$ & $31.9$ & $0.558$ \\
    DepthAnything3~\cite{depthanything3}   & $71.1$ & $0.173$ & $22.8$ & $0.441$ \\
    \textbf{Pose-JEPA}                     & \cellcolor{cthird}$84.2$ & \cellcolor{cthird}$0.128$ & \cellcolor{cthird}$15.8$ & \cellcolor{cthird}$0.328$ \\
    \hline
    \textit{Context$+$Pose as Input}\\
    \textbf{Pose-JEPA}                     & $80.9$ & $0.155$  & $19.9$  & $0.362$ \\
    \bottomrule
    \end{tabular}
    }
\end{table}

%% Ablation
\subsection{Ablation Study}
\label{sec:ablation_study}

We conducted an ablation study on the loss component and its impact on the predictor representation and the sampling method for pose estimation.

\begin{table*}[tb]
  \centering
  \caption{\textbf{Loss component ablation study.} We report performance in pose estimation, target view generation, and depth prediction. All results were tested on the same image pairs. Best values are in \textbf{bold}.}
  \label{tab:loss-components}
  \resizebox{1.0\linewidth}{!}{
  \begin{tabular}{l ccc ccccc cccc cccc}
    \toprule
    \multirow[b]{2}{*}{$\mathcal{L}_{\mathrm{L_1}}$} &
    \multirow[b]{2}{*}{$\mathcal{L}_{\text{SIGReg}}$} &
    \multirow[b]{2}{*}{$\mathcal{L}_{\text{nce}}$} &
    \multirow[b]{2}{*}{$\mathcal{L}_{\text{pert}}$} &
    \multicolumn{5}{c}{Pose Estimation} &
    \multicolumn{4}{c}{Target View Generation} &
    \multicolumn{4}{c}{Depth Prediction} \\
    \cmidrule(lr){5-9} \cmidrule(lr){10-13} \cmidrule(lr){14-17}
    & & & &
    AUC@5 $\uparrow$ & RRA@5 $\uparrow$ & RTA@5 $\uparrow$ &
    \makecell[c]{Med.\\rot.$\downarrow$} & \makecell[c]{Med.\\trans.$\downarrow$} &
    PSNR $\uparrow$ & SSIM $\uparrow$ & LPIPS $\downarrow$ & KID $\downarrow$ &
    $\delta_1\uparrow$ & AbsRel$\downarrow$ & SILog$\downarrow$ & RMSE$\downarrow$ \\
    \midrule
    \checkmark & --         & --         & --         & $10.7$ & $62.0$ & $27.5$ & $4.10$ & $9.75$ & $13.39$ & $0.279$ & $\mathbf{0.320}$ & $0.0108$ & $79.7$ & $0.157$ & $21.0$ & $0.408$ \\ % exp09
    \checkmark & \checkmark & --         & --         & $4.0$ & $67.0$ & $11.0$ & $3.85$ & $16.68$ & $12.07$ & $0.207$ & $0.396$ & $0.0122$ & $\mathbf{84.7}$ & $\mathbf{0.140}$ & $\mathbf{18.4}$ & $\mathbf{0.336}$ \\ % exp09s
    % \checkmark & -- & \checkmark & --         & $0.80$ & $15.5$ & $2.5$ & $9.47$ & $29.63$ & $13.10$ & $0.251$ & $0.323$ & $0.0059$ & $77.7$ & $0.154$ & $18.9$ & $0.396$ \\ % exp51
    % \checkmark & -- & -- &\checkmark & $17.5$ & $37.5$ & $60.5$ & $7.85$ & $3.51$ & $12.39$ & $0.218$ & $0.368$ & $0.0061$ & $77.6$ & $0.155$ & $19.6$ & $0.419$ \\ % exp52
    \checkmark & \checkmark & \checkmark & --         & $6.4$ & $77.0$ & $13.5$ & $3.28$ & $11.86$ & $12.20$ & $0.217$ & $0.399$ & $0.0165$ & $84.5$ & $0.151$ & $19.4$ & $0.366$ \\ % exp22
    \checkmark & \checkmark & --         & \checkmark & $24.6$ & $64.0$ & $60.5$ & $3.28$ & $4.07$ & $12.19$ & $0.204$ & $0.402$ & $\mathbf{0.0102}$ & $83.0$ & $0.150$ & $19.1$ & $0.359$ \\ % exp12
    % \checkmark & -- & \checkmark & \checkmark & $9.4$ & $33.5$ & $45.5$ & $8.61$ & $5.79$ & $12.51$ & $0.224$ & $0.361$ & $0.0054$ & $77.5$ & $0.157$ & $19.7$ & $0.425$ \\ % exp53
    \checkmark & \checkmark & \checkmark & \checkmark & $\mathbf{55.5}$ & $\mathbf{86.0}$ & $\mathbf{90.5}$ & $\mathbf{2.07}$ & $\mathbf{1.43}$ & $\mathbf{13.70}$ & $\mathbf{0.339}$ & $0.440$ & $0.0345$ & $80.9$ & $0.155$ & $19.9$ & $0.362$ \\ % exp27
    \bottomrule
  \end{tabular}
  }
\end{table*}

\noindent \textbf{Loss Component.}
\label{sec:ablation-loss}
We ablated the four loss terms in \cref{tab:loss-components}.
For pose estimation, $\mathcal{L}_{\text{pert}}$ primarily improved translation (RTA@5 $11.0$ to $60.5$), and reduced the median translation error ($16.68^\circ$ to $4.07^\circ$), while $\mathcal{L}_{\text{nce}}$ improved rotation (RRA@5 $67.0$ to $77.0$). 
The two terms were complementary, with the full objective achieving AUC@5 $55.5$ and a median error of $2.07^\circ$ and $1.43^\circ$ for rotation and translation.

For target view generation, the full objective achieved the strongest PSNR and SSIM, indicating that pose grounding also benefits prediction of unseen appearance.
In contrast, depth was strongest with $\mathcal{L}_{L_1}+\mathcal{L}_{\mathrm{SIGReg}}$ ($84.7$ $\delta_1$), suggesting a trade-off between shaping the latent space for pose retrieval and preserving geometric information useful for depth prediction. A full non-cumulative ablation is in the supplementary material (\cref{subsec:non-cumulative-ablation}).

\noindent \textbf{Contribution of Learned Representation.}
We studied how much of the pose estimation performance stems from the representation learned with the Pose-JEPA objective rather than from the DUSt3R-pretrained initialization, which already encodes strong 3D priors.
We compared models whose encoders are initialized with non-3D-supervised DINOv3~\cite{dinov3} and 3D-supervised DUSt3R~\cite{dust3r} (ours).
As shown in \cref{tab:representation_ablation}, DINOv3 initialization reached 81.3 AUC@30, 6.6 points below the 87.9 obtained with DUSt3R initialization.
We additionally trained only the predictor on top of a frozen DUSt3R encoder to isolate the effect of the Pose-JEPA objective on learning pose-grounded representations.
For the frozen DUSt3R, we excluded $\mathcal{L}_{\mathrm{SIGReg}}$ as it acts on the encoder. 
Training only the predictor on frozen DUSt3R features resulted in substantially lower pose estimation performance, reaching 65.1 AUC@30 since a frozen encoder prevents the latent landscape from being reshaped by our pose-grounding objectives.
This indicates that, while 3D-supervised initialization provides benefit, most of the final performance stems from learning the representation with the Pose-JEPA objective rather than directly inheriting it from 3D-pretrained features.

\begin{table}[t]
    \centering
    \caption{\textbf{Contribution of learned representation.} We compare pose estimation performance of Pose-JEPA initialized with the DUSt3R encoder (ours) or the DINOv3 encoder, as well as training only the predictor with a frozen DUSt3R encoder.}
    \label{tab:representation_ablation}
    \resizebox{\columnwidth}{!}{%
    \begin{tabular}{llccccccccccc}
        \toprule
        {Encoder} & {Training} &
        {AUC@5} & {AUC@15} & {AUC@30} &
        % \textbf{RRA@5} & \textbf{RRA@15} & \textbf{RRA@30} &
        % \textbf{RTA@5} & \textbf{RTA@15} & \textbf{RTA@30} &
        % \textbf{medRot} & \textbf{medTrans} 
        \\
        \midrule

        DUSt3R & Fine-tuned &
        \textbf{55.5} & \textbf{80.4} & \textbf{87.9} &
        % \textbf{86.0} & \textbf{95.5} & \textbf{96.0} &
        % \textbf{90.5} & \textbf{95.5} & \textbf{98.5} &
        % \textbf{2.07} & \textbf{1.43}  
        \\

        DINOv3 & Fine-tuned &
        44.2 & 70.9 & 81.3 &
        % 72.5 & 88.0 & 92.5 &
        % 85.0 & 93.0 & 97.5 &
        % 2.92 & 1.73 
        \\

        DUSt3R & Frozen &
        21.9 & 50.5 & 65.1 &
        % 47.5 & 75.0 & 84.5 &
        % 65.0 & 81.5 & 89.5 &
        % 5.42 & 3.39 
        \\

        \bottomrule
    \end{tabular}%
    }
\end{table}

\noindent \textbf{Search Decomposition.} We decoupled rotation and translation search to probe the best-case pose estimation performance of each component in isolation. 
In each decomposed setting, we fixed one component to its ground-truth value and sampled only over the other, reducing the search space to three degrees of freedom. 
The joint search achieved similar rotation accuracy to the rotation-only search (2.07° vs. 2.05°). In comparison, translation error increased from 0.84° to 1.43° when both components were optimized jointly, indicating stronger coupling in translation estimation.

\begin{table}[tb]
    \centering
    \caption{\textbf{Decoupled pose search.} Median rotation and translation errors are reported for joint search and decoupled search, where one component is fixed to ground truth, and the other is optimized.}  
    \resizebox{1.0\linewidth}{!}{
    \begin{tabular}{lcc}
    \hline
    Search Component & Med. rot. ($^\circ$) & Med. trans. ($^\circ$) \\
    \hline
    Rotation     & $2.05$ & $-$ \\
    Translation  & $-$ & $0.84$\\
    Both         & $2.07$ & $1.43$ \\
    \hline
    \end{tabular}
    }
\end{table}

\section{Limitations and Future Work}
\label{sec:limitation_future_work}

While our results demonstrate the potential of learning a pose-grounded and predictive latent representation with JEPA, several limitations remain to be addressed.

\noindent\textbf{Pose Supervision.}
Training requires relative poses for each image pair to condition the predictor, despite the loss being defined entirely in representation space.
Removing this requirement by jointly predicting pose and representation would enable training on unposed videos in a fully self-supervised manner.

\noindent\textbf{Generalization.}
Our evaluation is confined to WildRGB-D, which is predominantly object-centric and indoor.
Generalization to more diverse environments and camera motions remains to be evaluated.
% Furthermore, reducing the dependence on domain-specific data remains a challenge for JEPA-based world models. 
More broadly, reducing the dependence on domain-specific data remains an open challenge for JEPA-based world models in general, rather than a limitation unique to Pose-JEPA.

\noindent\textbf{Beyond Pairwise Prediction.}
Extending Pose-JEPA to support multi-view aggregation, longer autoregressive rollouts, and dynamic scenes is an important direction towards developing a world model capable of handling ego-motion in the wild.

% \noindent\textbf{Inference cost.}
% Recovering a pose by latent search trades computation for the absence of a pose head.
% To reach current performance, a pair requires $400\times30$ predictor forward passes under CEM, whereas the feed-forward baselines~\cite{vggt,depthanything3,reloc3r} resolve a pair in a single pass.
% Since $E(a)$ is differentiable with respect to $a$, this cost could be cut by refining the CEM solution with gradient descent or by amortizing the search into a learned proposal distribution.

% \noindent\textbf{Competing Training objectives.}
% Our ablation (Tab.~\ref{tab:loss-components}) shows that no single checkpoint is best at everything.
% The pose-landscape terms that make the latent pose-discriminative also degrade the depth accuracy.
% Shaping the representation for pose retrieval, therefore, costs some semantic and geometric detail in the predictor's latent space.
% Likewise, the decoded images and depth maps recover global geometry and layout but not the fine surface detail of other methods trained with images and depth as the training objective.
% Post-training JEPA with generative objectives in the latent space could help recover this detail while preserving the pose-groundedness of the representation.

\section{Conclusion}
\label{sec:conclusion}
We introduced Pose-JEPA, a camera-pose-conditioned JEPA that learns pose-grounded predictive representations for 3D vision.
Our experiments demonstrated that relative camera pose can be recovered through latent-space search, without an explicit pose head or geometric decoder. 
Furthermore, the predicted latent supports target view generation and depth prediction through decoding, enabling a single model to address multiple 3D vision tasks. 
Pose-JEPA achieves competitive performance across these tasks, highlighting the potential of predictive latent representations for 3D vision.

\section*{Acknowledgements}
\label{sec:acknowledgement}
This work was supported in part by JST BOOST under Grant JPMJBS2409.

{
    \small
    \bibliographystyle{ieeenat_fullname}
    \bibliography{main}
}

\input{sec/6_suppl}

\end{document}

%% file: preamble.tex
\DeclareMathOperator*{\argmin}{arg\,min}

%% file: my_macro.tex
\newcommand{\blah}{\textcolor{blue}{\it blah-blah-blah blah-blah blah-blah-blah-blah blah-blah-blah blah-blah-blah blah-blah blah-blah-blah-blah blah-blah-blah blah blah-blah-blah blah-blah blah-blah-blah-blah blah-blah-blah blah blah-blah-blah blah-blah blah-blah-blah-blah blah-blah-blah blah blah-blah-blah blah-blah blah-blah-blah-blah blah-blah-blah blah blah-blah-blah blah-blah blah-blah-blah-blah blah-blah-blah. }}

% \message{The column width is: \the\columnwidth} % 252.0pt
% \message{The text width is: \the\textwidth} % 516.0pt

%% file: sec/6_suppl.tex
\clearpage
\renewcommand{\thefigure}{S\arabic{figure}}
\renewcommand{\thetable}{S\arabic{table}}
\renewcommand{\thepage}{S\arabic{page}}
\setcounter{figure}{0}
\setcounter{table}{0}
\setcounter{page}{1}
\maketitlesupplementary
\appendix

This supplementary material provides implementation details, additional qualitative analysis of the learned representations, runtime comparisons, and additional results on target-view depth prediction.
% and training-set scaling.

\begin{figure*}[!t]
  \centering
  \includegraphics[width=\linewidth]{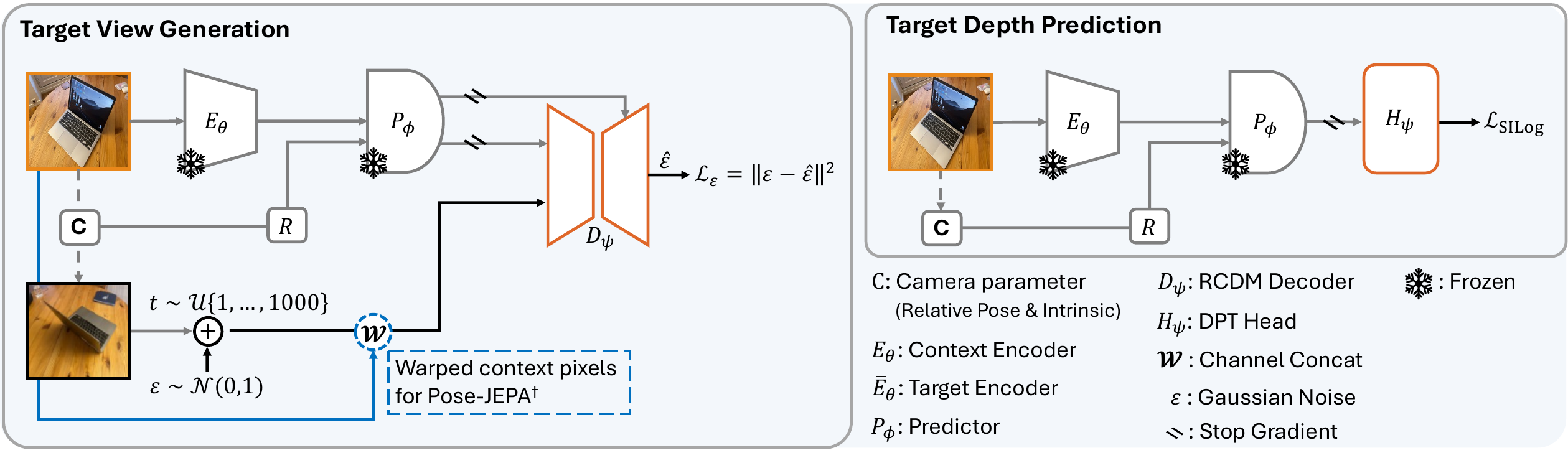}
    \caption{\textbf{Overview of target view generation and depth prediction training.} Both the RCDM decoder $D_{\psi}$ and the DPT head $H_{\psi}$ are trained on top of the frozen encoder $\ctxEnc$ and predictor $\predictor$.}  
    \label{fig:decoder_model}
\end{figure*}

\begin{figure*}[!t]
  \centering
  \includegraphics[width=\linewidth]{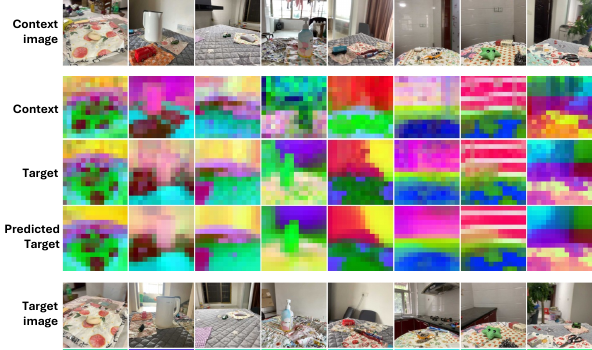}
    \caption{\textbf{PCA visualizations.} The top three PCA components are visualized as RGB images for the Context, Target, and Predicted feature maps on the evaluation scenes.}  
    \label{fig:pca_visualization}
\end{figure*}

\section{Implementation Details}
\label{sec:sup_implementation}

\noindent\textbf{Encoder.}
Both encoders are ViT-L/16~\cite{vit} ($\sim$303M params; 24 layers, 16 heads, width 1024), mapping a $224\times224$ input to $196$ tokens. 
The context encoder $\ctxEnc$ is trained while the target encoder $\tgtEnc$ is updated as its EMA with momentum of $0.99925$, following common practice to prevent representational collapse~\cite{ijepa}.
Following~\cite{vjepa21}, we apply deep supervision at depths $\{6,12,18,24\}$.
Both encoders output these four levels, which are layer-normalized independently and concatenated along the feature dimension, giving $\ctxLatent,\tgtLatent\in\mathbb{R}^{196\times4096}$.
In our experiments, we initialized the encoder from the publicly available DUSt3R~\cite{dust3r} model (\textit{DUSt3R\_ViTLarge\_BaseDecoder\_224\_linear}).

\noindent\textbf{Predictor.}
The predictor $\predictor$ matches the encoder's depth and width (24 blocks, width 1024, 16 heads) but has $\sim$463M parameters due to the pose-conditioning modulation layers and uses 2D RoPE over the same patch grid. 
A 2-layer MLP fuses $\ctxLatent$ down to width 1024, and a zero-initialized linear head maps the output back to all four levels at once.
The loss is computed per level and averaged.

\noindent\textbf{Pose Conditioning.}
We encode the camera parameter $\cameraCond$ as a per-patch raymap~\cite{rig3r} $\raymap(\cameraCond)\in\mathbb{R}^{196\times6}$ rather than as a global vector.
Each row holds two quantities expressed in the context frame.
The first is the camera origin, shared across all patches, which carries the relative translation.
The second is the unit ray through the patch center, obtained by unprojecting that pixel with the target intrinsics and rotating it into the context frame, so that the relative rotation is encoded spatially.
Every target patch therefore receives its own viewing direction, instead of having to infer how a single pose vector interacts with the token grid.
The raymap is linearly projected and injected at every predictor block via AdaLN-Zero~\cite{dit}.
% Empirically, this condition is stronger than in-context tokens or cross-attention (Tab.~\ref{tab:cond_ablation}).

\noindent\textbf{Pose-JEPA Training.}
Input images were center-cropped and resized to $224\times224$, with camera intrinsics adjusted accordingly.
Pose-JEPA was trained for $100$ epochs on $50{,}000$ image pairs with a batch size of $256$.
The learning rate was linearly warmed up from $2{\times}10^{-5}$ to $5{\times}10^{-5}$ over the first $15$ epochs and then decayed to $0$ following a cosine schedule, while the weight decay followed a cosine schedule ending at $0.04$.
We set the loss weights to $\lambda_{\mathrm{SIGReg}}{=}0.1$, $\lambda_{\mathrm{nce}}{=}0.1$, and $\lambda_{\mathrm{pert}}{=}1.0$, with temperature $\tau{=}0.5$ and margin $\gamma{=}0.05$.
For $\mathcal{L}_{\mathrm{pert}}$, the perturbed camera parameters were generated by applying a $5^\circ$--$45^\circ$ rotation offset to the ground-truth pose and adding Gaussian noise with $\sigma{=}0.10$ to the translation.

\noindent\textbf{Target View Generation.}
We decode $\predLatent$ back into pixels with an RCDM~\cite{rcdm}, the representation-conditioned decoder used as a probe in I-JEPA~\cite{ijepa} (\cref{fig:decoder_model}).
The decoder $D_{\psi}$ operates directly in pixel space at $128\times128$ ($132.7$M params) and is trained from random initialization, so it carries no pretrained image prior.
The four levels of $\predLatent$ enter solely through cross-attention at the two coarsest resolutions, as $196$ tokens of width $4096$.
We train with $\epsilon$-prediction over $1000$ timesteps under a squared-cosine noise schedule and conditioning dropout $p{=}0.1$, using AdamW at lr $5\times10^{-5}$ (cosine decay, $2$ warm-up epochs), gradient clipping $1.0$, and batch size $8$, on WildRGB-D~\cite{wildrgbd} pairs; sampling uses $50$ deterministic denoising steps without classifier-free guidance.
We additionally train a hybrid decoder (\textit{Pose-JEPA$^{\dag}$} and \textit{Pose-JEPA$^{\ddag}$}) that receives the covisible context pixels, forward-warped into the target view with context depth, concatenated to the noisy input channels alongside a coverage mask, while $\predLatent$ conditions through cross-attention as before. \textit{Pose-JEPA$^{\dag}$} uses predicted depth and \textit{Pose-JEPA$^{\ddag}$} uses ground truth depth.

\noindent\textbf{Depth Prediction.}
We train a DPT~\cite{dpt} head ($15.3$M params) on top of the frozen encoder and predictor to regress log-depth in the target view from the predicted target-view latent $\predLatent$ (\cref{fig:decoder_model}).
The predictor output is re-normalized and split back into its four levels $\{6,12,18,24\}$, which replace the four intermediate ViT features that DPT fuses.
The target view contributes only its depth map and validity mask to the loss.
Its pixels are never input, so the geometry read out by the head comes solely from the context encoding and the relative pose.
We train only the head for $25$ epochs with the scale-invariant logarithmic error (SILog)~\cite{si-log} at $\lambda=0.5$, AdamW at lr $10^{-4}$ ($2$ warm-up epochs, cosine to $10^{-6}$), weight decay $0.01$, gradient clipping $1.0$, batch size $12$, and bfloat16 autocast, on WildRGB-D~\cite{wildrgbd} image pairs with a frame gap of $3$ and real sensor depth.

\noindent\textbf{Training and Evaluation.}
Training was done on an NVIDIA GeForce RTX 5090 GPU with 32GB VRAM and a 14th Gen Intel Core i9-14900KF CPU and 128GB RAM.
All evaluations were conducted on an NVIDIA RTX 6000 Ada Generation GPU with 48GB VRAM and an Intel Core i9-12900 CPU with 64GB RAM.
We evaluated on the official WildRGB-D test split and randomly sampled one image pair from 200 test scenes, with a relative rotation of $100^\circ$--$180^\circ$ and covisibility greater than $0.02$.
For all baseline methods, we used their officially released checkpoints.
WildRGB-D~\cite{wildrgbd} is included in the training data of MASt3R~\cite{mast3r}, VGGT~\cite{vggt}, DepthAnything3~\cite{depthanything3}, and SEVA~\cite{stable-virtual-camera}, but not in that of DUSt3R~\cite{dust3r}, Reloc3r~\cite{reloc3r}, MapAnything~\cite{mapanything}, Flash3D~\cite{flash3d}, LVSM~\cite{lvsm}, or ViewCrafter~\cite{viewcrafter}.
We evaluated Pose-JEPA at \(224\times224\), while each baseline is evaluated at its native input resolution using its officially released checkpoint without additional fine-tuning.

\section{Further Results and Analysis}
\label{sec:additional_results}

\subsection{Qualitative Analysis of Learned Features}
\label{sec:pca}

\cref{fig:pca_visualization} visualizes the top three PCA components of the context, target, and predicted feature maps as RGB.
A single PCA basis was fitted per batch and shared across all three, so colors are directly comparable within the figure.
The components align with object boundaries and scene layout, indicating that the representation retains scene content. 
The predictor produces feature maps that encode the target's structure from context and relative pose alone.
% Without $\mathcal{L}_{\mathrm{SIGReg}}$ we observed the representation collapsing to low-frequency gradients that are nearly identical across scenes.

% \begin{figure}[!t]
%   \centering
%   \includegraphics[width=\columnwidth]{figures/pca_visualization_ours_half.pdf}
%   % \includegraphics[height=0.92\textheight,keepaspectratio]{figures/pca_visualization.pdf}
%   % \setlength{\abovecaptionskip}{-15pt}
%     \caption{\textbf{PCA visualizations.} Top-3 PCA components, shown as RGB, for the Context, Target, and predicted feature maps on the evaluation scenes.}  
%     \label{fig:pca_visualization}
% \end{figure}

\subsection{Depth Prediction from Context and Pose}
We verify the feasibility of target-view depth prediction with Pose-JEPA.
By design, the baseline methods cannot generate depth for an unobserved view, so we reconstruct the scene from their context view(s), render the resulting geometry into the target frame using the ground-truth pose, and assign zero depth to pixels that no reconstructed surface projects onto.
\cref{tab:non-visible_depth} reports, for each number of context images, how much of the target frame the reconstruction explains together with the resulting depth accuracy.
We report $\delta_1$ in two forms: $\delta_1^{\text{p}}$, scored on the reconstructed partial region alone, and $\delta_1^{\text{f}}$, scored on the full frame.
For all methods, we align each predicted depth map to the ground truth by a single per-frame scalar before computing $\delta_1$.

On the reconstructed region alone, every baseline achieved high accuracy, reaching 67.0 to 86.5 $\delta_1^{\text{p}}$ from a single context view.
Scored over the whole target, the same predictions collapsed to 7.4 to 32.2 $\delta_1^{\text{f}}$, since one context view explains only 10.9 to 35.7\% of the frame and every unreconstructed pixel failed the threshold.
What limits these methods is therefore how much of the target they reconstruct, not how well they estimate the part they can see.
Adding context views confirmed this, as full-frame accuracy increased monotonically for every method, from 32.2 to 70.5 for VGGT~\cite{vggt} and from 25.3 to 56.7 for DepthAnything3~\cite{depthanything3} between one and five views.
The gain tracked coverage rather than depth quality, as VGGT's $\delta_1^{\text{p}}$ stayed between 86.5 and 94.6 across this range while its $\delta_1^{\text{f}}$ gained 38.3 points, and DepthAnything3's $\delta_1^{\text{p}}$ in fact fell from 75.6 to 71.6 while it gained 31.4.
Coverage therefore bounds full-frame accuracy, and even five context views reach at most 79.4\%.

Pose-JEPA assigns depth to every target pixel from a single context image.
On the regions reconstructed by the baselines, Pose-JEPA achieved $\delta_1^{\text{p}}=80.9$, trailing VGGT and MASt3R~\cite{mast3r}. However, Pose-JEPA predicts depth for the entire target frame, so its full-frame accuracy remained 80.9, exceeding the best baseline $\delta_1^{\text{f}}$ of 70.5 (VGGT with five context views) by 10.4 points.

\begin{table}[!ht]
  \centering
    \caption{\textbf{Target-view depth accuracy.} Baselines reconstruct from their context view(s) and are rendered into the target frame with the ground-truth pose; unfilled pixels are assigned zero depth. Cov is the percentage of average valid ground-truth pixels covered, $\delta_1^{\text{p}}$ is scored on the reconstructed region alone and $\delta_1^{\text{f}}$ on the full frame, so $\delta_1^{\text{f}} \leq \text{Cov}$ for any warping-based method. Pose-JEPA predicts densely, so Cov is 100, and the two $\delta_1$ variants coincide.}
      \label{tab:non-visible_depth}
      \resizebox{1.0\linewidth}{!}{
      \begin{tabular}{llccc}
      \toprule
      Method & Ctx & Cov$\uparrow$ & $\delta_1^{\text{f}}\uparrow$ & $\delta_1^{\text{p}}\uparrow$ \\
      \midrule
      \multirow{2}{*}{DUSt3R~\cite{dust3r}}
        & 1 & 10.9 &  7.4 & 71.4 \\
        & 2 & 19.5 & 14.5 & 73.6 \\
      \cmidrule(lr){1-5}
      \multirow{2}{*}{MASt3R~\cite{mast3r}}
        & 1 & 35.7 & 30.4 & 84.0 \\
        & 2 & 50.3 & 44.9 & 89.1 \\
      \cmidrule(lr){1-5}
      \multirow{4}{*}{VGGT~\cite{vggt}}
        & 1 & 35.4 & 32.2 & 86.5 \\
        & 2 & 49.9 & 46.6 & 93.1 \\
        & 3 & 59.5 & 56.5 & 94.6 \\
        & 5 & 76.6 & 70.5 & 91.7 \\
      \cmidrule(lr){1-5}
      \multirow{4}{*}{MapAnything~\cite{mapanything}}
        & 1 & 32.1 & 20.5 & 67.0 \\
        & 2 & 49.2 & 33.2 & 67.7 \\
        & 3 & 60.2 & 40.3 & 67.9 \\
        & 5 & 77.3 & 49.9 & 64.0 \\
      \cmidrule(lr){1-5}
      \multirow{4}{*}{DepthAnything3~\cite{depthanything3}}
        & 1 & 34.6 & 25.3 & 75.6 \\
        & 2 & 50.6 & 40.7 & 81.8 \\
        & 3 & 61.2 & 47.9 & 79.6 \\
        & 5 & 79.4 & 56.7 & 71.6 \\
      \midrule
      \textbf{Pose-JEPA} & 1 & 100.0 & 80.9 & 80.9 \\
      \bottomrule
      \end{tabular}
    }
\end{table}

\subsection{Different Rotation Parameterization}

We compared rotation parameterizations for predictor conditioning using quaternions, Euler angles (following~\cite{vjepa2}), 6D rotation representation~\cite{6drot}, and the raymap in \cref{tab:rot_param}.
Raymap substantially outperformed all alternative parameterizations, achieving 87.9 AUC@30 compared with 69.4 for the best alternative, 6D.
The largest improvement was observed in rotation estimation, where raymap reduced the median rotation error from 7.40$^\circ$ with 6D to 2.07$^\circ$, a substantially larger relative improvement than that observed for translation.
While 6D improved over quaternion and Euler parameterizations in terms of AUC and rotation error, it exhibited a higher median translation error of 4.70$^\circ$, whereas raymap achieved the lowest median errors for both rotation (2.07$^\circ$) and translation (1.43$^\circ$).
We found ray-based parameterization to be more effective for camera pose grounding in representation than conventional rotation parameterizations.

\begin{table}[t]
    \centering
    \caption{\textbf{Comparison of rotation parameterizations.} We report relative pose estimation performance using different rotation parameterizations for predictor conditioning.}
    \label{tab:rot_param}
    \resizebox{\columnwidth}{!}{%
    \begin{tabular}{l ccc ccc ccc cc}
    \toprule
    & \multicolumn{3}{c}{AUC $\uparrow$} 
    % & \multicolumn{3}{c}{RRA $\uparrow$} 
    % & \multicolumn{3}{c}{RTA $\uparrow$} 
    & \multicolumn{2}{c}{Median error $\downarrow$} 
    \\
    \cmidrule(lr){2-4} 
    \cmidrule(lr){5-6} 
    % \cmidrule(lr){8-10}
    % \cmidrule(lr){11-12}
    Method & @5 & @15 & @30 
    % & @5 & @15 & @30 
    % & @5 & @15 & @30 
    & Rot. & Trans. 
    \\
    \midrule
    Quaternion & $5.4$ & $18.7$ & $36.8$ 
    % & $11.5$ & $37.5$ & $68.5$ 
    % & $85.5$ & $\mathbf{97.0}$ & $98.5$
    & $20.98$ & $2.44$ 
    \\
    Euler & $12.1$ & $36.9$ & $57.8$ 
    % & $24.0$ & $67.0$ & $88.5$ 
    % & $81.0$ & $96.0$ & $\mathbf{100.0}$ 
    & $10.46$ & $2.04$ 
    \\
    6D & $15.6$ & $47.4$ & $69.4$ 
    % & $33.0$ & $83.0$ & $95.5$ 
    % & $50.5$ & $89.5$ & $98.0$ 
    & $7.40$ & $4.70$ 
    \\
    \midrule
    Raymap & $\mathbf{55.5}$ & $\mathbf{80.4}$ & $\mathbf{87.9}$ 
    % & $\mathbf{86.0}$ & $\mathbf{95.5}$ & $\mathbf{96.0}$ 
    % & $\mathbf{90.5}$ & $95.5$ & $98.5$ 
    & $\mathbf{2.07}$ & $\mathbf{1.43}$ 
    \\
    \bottomrule
    \end{tabular}%
    }
\end{table}

\begin{table*}[!t]
  \centering
  \caption{\textbf{Loss component ablation for pose estimation.}
  We report pose estimation performance for different combinations of loss components.
  Best values are in \textbf{bold}.}
  \label{tab:loss-components-pose}
  \resizebox{0.85\linewidth}{!}{
  \begin{tabular}{lccc ccc ccc ccc cc}
    \toprule
    \multirow[b]{3}{*}{$\mathcal{L}_{\mathrm{L_1}}$} &
    \multirow[b]{3}{*}{$\mathcal{L}_{\text{SIGReg}}$} &
    \multirow[b]{3}{*}{$\mathcal{L}_{\text{nce}}$} &
    \multirow[b]{3}{*}{$\mathcal{L}_{\text{pert}}$} &
    \multicolumn{11}{c}{Pose Estimation} \\
    \cmidrule(lr){5-15}
    & & & &
    \multicolumn{3}{c}{AUC $\uparrow$} &
    \multicolumn{3}{c}{RRA $\uparrow$} &
    \multicolumn{3}{c}{RTA $\uparrow$} &
    \multirow[b]{2}{*}{\makecell[c]{Med.\\rot.$\downarrow$}} &
    \multirow[b]{2}{*}{\makecell[c]{Med.\\trans.$\downarrow$}} \\
    \cmidrule(lr){5-7} \cmidrule(lr){8-10} \cmidrule(lr){11-13}
    & & & &
    @5 & @15 & @30 &
    @5 & @15 & @30 &
    @5 & @15 & @30 & & \\
    \midrule

    \checkmark & -- & -- & -- &
    $10.7$ & $38.8$ & $61.5$ &
    $62.0$ & $96.0$ & $98.0$ &
    $27.5$ & $72.0$ & $96.0$ &
    $4.10$ & $9.75$ \\

    \checkmark & \checkmark & -- & -- &
    $4.0$ & $21.3$ & $41.5$ &
    $67.0$ & $96.0$ & $\mathbf{98.5}$ &
    $11.0$ & $46.0$ & $75.0$ &
    $3.85$ & $16.68$ \\

    \checkmark & -- & \checkmark & -- &
    $0.8$ & $6.2$ & $21.3$ &
    $15.5$ & $69.0$ & $89.0$ &
    $2.5$ & $19.5$ & $51.0$ &
    $9.47$ & $29.63$ \\

    \checkmark & -- & -- & \checkmark &
    $17.5$ & $42.8$ & $59.2$ &
    $37.5$ & $68.5$ & $80.0$ &
    $60.5$ & $86.5$ & $97.0$ &
    $7.85$ & $3.51$ \\

    \checkmark & \checkmark & \checkmark & -- &
    $6.4$ & $29.5$ & $54.4$ &
    $77.0$ & $\mathbf{97.0}$ & $98.0$ &
    $13.5$ & $61.5$ & $91.0$ &
    $3.28$ & $11.86$ \\

    \checkmark & \checkmark & -- & \checkmark &
    $24.6$ & $57.6$ & $75.0$ &
    $64.0$ & $92.0$ & $97.0$ &
    $60.5$ & $90.5$ & $96.0$ &
    $3.28$ & $4.07$ \\

    \checkmark & -- & \checkmark & \checkmark &
    $9.4$ & $36.4$ & $56.1$ &
    $33.5$ & $66.0$ & $82.5$ &
    $45.5$ & $84.0$ & $96.5$ &
    $8.61$ & $5.79$ \\

    \checkmark & \checkmark & \checkmark & \checkmark &
    $\mathbf{55.5}$ & $\mathbf{80.4}$ & $\mathbf{87.9}$ &
    $\mathbf{86.0}$ & ${95.5}$ & $96.0$ &
    $\mathbf{90.5}$ & $\mathbf{95.5}$ & $\mathbf{98.5}$ &
    $\mathbf{2.07}$ & $\mathbf{1.43}$ \\

    \bottomrule
  \end{tabular}
  }
\end{table*}

\begin{table*}[!t]
  \centering
  \caption{\textbf{Loss component ablation for target view generation and depth prediction.}
  We report target view generation and depth prediction performance for different combinations of loss components.
  Best values are in \textbf{bold}.}
  \label{tab:loss-components-generation-depth}
  \resizebox{0.9\linewidth}{!}{
  \begin{tabular}{lccc cccc cccc}
    \toprule
    \multirow[b]{2}{*}{$\mathcal{L}_{\mathrm{L_1}}$} &
    \multirow[b]{2}{*}{$\mathcal{L}_{\text{SIGReg}}$} &
    \multirow[b]{2}{*}{$\mathcal{L}_{\text{nce}}$} &
    \multirow[b]{2}{*}{$\mathcal{L}_{\text{pert}}$} &
    \multicolumn{4}{c}{Target View Generation} &
    \multicolumn{4}{c}{Depth Prediction} \\
    \cmidrule(lr){5-8} \cmidrule(lr){9-12}
    & & & &
    PSNR $\uparrow$ &
    SSIM $\uparrow$ &
    LPIPS $\downarrow$ &
    KID $\downarrow$ &
    $\delta_1\uparrow$ &
    AbsRel $\downarrow$ &
    SILog $\downarrow$ &
    RMSE $\downarrow$ \\
    \midrule

    \checkmark & -- & -- & -- &
    $13.39$ & $0.279$ & $\mathbf{0.320}$ & $0.0108$ &
    $79.7$ & $0.157$ & $21.0$ & $0.408$ \\

    \checkmark & \checkmark & -- & -- &
    $12.07$ & $0.207$ & $0.396$ & $0.0122$ &
    $\mathbf{84.7}$ & $\mathbf{0.140}$ & $\mathbf{18.4}$ & $\mathbf{0.336}$ \\

    \checkmark & -- & \checkmark & -- &
    $13.10$ & $0.251$ & $0.323$ & $0.0059$ &
    $77.7$ & $0.154$ & $18.9$ & $0.396$ \\

    \checkmark & -- & -- & \checkmark &
    $12.39$ & $0.218$ & $0.368$ & $0.0061$ &
    $77.6$ & $0.155$ & $19.6$ & $0.419$ \\

    \checkmark & \checkmark & \checkmark & -- &
    $12.20$ & $0.217$ & $0.399$ & $0.0165$ &
    $84.5$ & $0.151$ & $19.4$ & $0.366$ \\

    \checkmark & \checkmark & -- & \checkmark &
    $12.19$ & $0.204$ & $0.402$ & ${0.0102}$ &
    $83.0$ & $0.150$ & $19.1$ & $0.359$ \\

    \checkmark & -- & \checkmark & \checkmark &
    $12.51$ & $0.224$ & $0.361$ & $\mathbf{0.0054}$ &
    $77.5$ & $0.157$ & $19.7$ & $0.425$ \\

    \checkmark & \checkmark & \checkmark & \checkmark &
    $\mathbf{13.70}$ & $\mathbf{0.339}$ & $0.440$ & $0.0345$ &
    $80.9$ & $0.155$ & $19.9$ & $0.362$ \\

    \bottomrule
  \end{tabular}
  }
\end{table*}

\subsection{Non-cumulative Loss Ablation}
\label{subsec:non-cumulative-ablation}
We conducted a non-cumulative loss ablation to isolate the individual contributions of the pose-targeted losses in \cref{tab:loss-components-pose} and \cref{tab:loss-components-generation-depth}.

For pose estimation (\cref{tab:loss-components-pose}), adding $\mathcal{L}_{\mathrm{nce}}$ to $\mathcal{L}_{\mathrm{L_1}}$ alone resulted in 21.3 AUC@30, while $\mathcal{L}_{L_1}+\mathcal{L}_{\mathrm{pert}}$ resulted in 59.2.
Combining both pose-targeted losses without $\mathcal{L}_{\mathrm{SIGReg}}$ resulted in 56.1 AUC@30, substantially below the 87.9 AUC@30 of the full objective.
This indicates that the strong pose estimation performance arose from the interaction between SIGReg and the pose-targeted losses rather than from either pose-targeted loss independently.

For target view generation (\cref{tab:loss-components-generation-depth}), removing $\mathcal{L}_{\mathrm{SIGReg}}$ had a comparatively smaller effect, with the non-SIGReg variants retaining similar generation quality across PSNR, SSIM, and LPIPS.
The full objective nevertheless achieved the highest PSNR and SSIM when decoding solely from the predicted latent, suggesting that the pose-grounding objectives also benefited the prediction of unseen appearance.

For depth prediction (\cref{tab:loss-components-generation-depth}), removing $\mathcal{L}_{\mathrm{SIGReg}}$ consistently degraded performance, with variants using the pose-targeted losses without SIGReg obtaining $\delta_1$ values of 77.5--77.7 and RMSE values of 0.396--0.425.
$\mathcal{L}_{L_1}+\mathcal{L}_{\mathrm{SIGReg}}$ achieved the best depth prediction performance ($\delta_1$ of 84.7, AbsRel of 0.140, and RMSE of 0.336), while incorporating the pose-targeted losses reduced depth accuracy.
These results suggest a trade-off between shaping the latent space for pose discrimination and preserving geometric information useful for depth prediction.
This behavior is consistent with the role of SIGReg~\cite{lejepa}, which regularizes the latent distribution to avoid collapsed solutions and encourage information to be distributed across the representation.

\subsection{Inference Time}
\cref{tab:time} reports inference time for the three tasks.
For target view generation, we measured \textit{Pose-JEPA$^{\dag}$}, and for depth prediction, we timed the \textit{Context + Pose as Input} setting of \cref{tab:depth-estimation}.

\begin{table}[!h]
    \centering
    \caption{\textbf{Inference time across the three tasks.} We report inference time on pose estimation (Pose), target view generation (Image), and depth prediction (Depth). Dashes mark tasks a method does not support.}
    \label{tab:time}
    \resizebox{1.0\linewidth}{!}{
    \begin{tabular}{lccc}
    \toprule
     & Pose & Image & Depth \\
    Method & (s/pair) & (s/frame) & (s/frame) \\
    \midrule
    \multicolumn{4}{l}{\textit{Multi-view geometry}} \\
    VGGT~\cite{vggt}                        & 0.12 & --    & 0.069\\
    MapAnything~\cite{mapanything}          & 0.08 & --    & 0.051 \\
    DepthAnything3~\cite{depthanything3}    & 0.06 & --    & 0.038 \\
    \midrule
    \multicolumn{4}{l}{\textit{Two-view geometry}} \\
    DUSt3R~\cite{dust3r}                    & 0.14 & --    & 0.132 \\
    MASt3R~\cite{mast3r}                    & 0.21 & --    & 0.206 \\
    Reloc3r~\cite{reloc3r}                  & 0.03 & --    & -- \\
    \midrule
    \multicolumn{4}{l}{\textit{Novel view synthesis}} \\
    Flash3D~\cite{flash3d}                  & --   & 2.35  & -- \\
    LVSM~\cite{lvsm}                        & --   & 0.01  & -- \\
    ViewCrafter~\cite{viewcrafter}          & --   & 49.6  & -- \\
    SEVA~\cite{stable-virtual-camera}       & --   & 11.03 & -- \\
    \midrule
    \textbf{Pose-JEPA}                      & 36.5 & 0.29 & 0.089 \\
    \bottomrule
    \end{tabular}
    }
\end{table}

\noindent\textbf{Pose Estimation.}
The two-view models were the slowest of the baselines, taking 0.21\,s for MASt3R~\cite{mast3r} and 0.14\,s for DUSt3R~\cite{dust3r}, as the relative pose is recovered by aligning densely regressed point maps.
Multi-view models with an explicit camera head took 0.06 to 0.12\,s, and Reloc3r~\cite{reloc3r} took 0.03\,s by directly regressing relative pose without any 3D intermediate.
Pose-JEPA took 36.5\,s per pair.
This was the cost of the test-time search rather than the network.
We scored $1.2\times10^{4}$ candidate relative poses in batches, which amortized to roughly 3\,ms per candidate compared with the 0.041\,s of a single unbatched predictor pass.
Reducing the CEM search budget traded pose estimation accuracy for latency. 
Using 400 samples over 10 CEM steps, instead of the 30 steps used for the main results, reduced inference time by $2.85\times$ at the cost of 2.97 AUC@30.

\noindent\textbf{Target View Generation.}
The diffusion-based methods took 49.6\,s for ViewCrafter~\cite{viewcrafter} and 11.03\,s for SEVA~\cite{stable-virtual-camera}, while LVSM~\cite{lvsm} took 0.01\,s but achieved the worst LPIPS score at 0.710 LPIPS (\cref{tab:image_gen}, \cref{fig:image-gen}).
Pose-JEPA took 0.29\,s, $38\times$ faster than SEVA, substantially faster than the diffusion-based baselines, while achieving 0.416 LPIPS (\cref{tab:image_gen}).

\noindent\textbf{Depth Prediction.}
The baselines took between 0.038 and 0.206\,s, but all of them require the target image as input.
Pose-JEPA took 0.089\,s to predict depth for an unobserved target view, of which 0.041\,s was the predictor pass that predicts the target-view latent and 0.048\,s was the DPT head.

%% file: main.bib
@String{PAMI={IEEE Transactions on Pattern Analysis and Machine Intelligence}}

@String{C3DV={Proc. of International Conference on 3D Vision (3DV)}}

@String{CVPR={Proc. of Conference on Computer Vision and Pattern Recognition (CVPR)}}

@String{ECCV={Proc. of European Conference on Computer Vision (ECCV)}}

@String{ICCV={Proc. of International Conference on Computer Vision (ICCV)}}

@String{TOG={ACM Transactions on Graphics (TOG)}}

@String{SIG_CONF={ACM SIGGRAPH Conference Proceedings}}

@String{SIGA_CONF={ACM SIGGRAPH Asia Conference Proceedings}}

@String{NIPS={Advances in neural information processing systems}}

@String{ICLR={Proc. of International Conference on Learning Representations (ICLR)}}

@String{ICML={Proc. of the International Conference on Machine Learning (ICML)}}

@String(TIP={IEEE Transactions on Image Processing})

@string(TMLR={Transactions on Machine Learning Research})

@String(PAMI  = {IEEE TPAMI})

@String(C3DV = {3DV})

@String(CVPR  = {CVPR})

@String(ICCV  = {ICCV})

@String(ECCV  = {ECCV})

@String(TOG   = {ACM TOG})

@String{SIG_CONF={ACM SIGGRAPH Conf}}

@String{SIGA_CONF={ACM SIGGRAPH Asia Conf}}

@String{ICLR = {ICLR}}

@String{ICML = {ICML}}

@String(TIP   = {IEEE TIP})

@String{NIPS={NeurIPS}}

@String{ICLR={ICLR}}

@String{ICML={ICML}}

@string{TMLR={TMLR}}

@inproceedings{dpt,
  title={Vision transformers for dense prediction},
  author={Ranftl, Ren{\'e} and Bochkovskiy, Alexey and Koltun, Vladlen},
  booktitle=ICCV,
  year={2021},
  pages={12159--12168},
}

@inproceedings{posecontrast,
  author = {Xiao, Yang and Du, Yuming and Marlet, Renaud},
  title = {{PoseContrast}: Class-Agnostic Object Viewpoint Estimation in the Wild with Pose-Aware Contrastive Learning},
  booktitle = C3DV,
  year = {2021},
  pages = {74--84},
}

@inproceedings{vit,
    title={An Image is Worth 16x16 Words: Transformers for Image Recognition at Scale},
    author={Alexey Dosovitskiy and Lucas Beyer and Alexander Kolesnikov and Dirk Weissenborn and Xiaohua Zhai and Thomas Unterthiner and Mostafa Dehghani and Matthias Minderer and Georg Heigold and Sylvain Gelly and Jakob Uszkoreit and Neil Houlsby},
  booktitle = ICLR,
  year = {2021},
}

@inproceedings{dit,
  author = {Peebles, William and Xie, Saining},
  title = {Scalable diffusion models with transformers},
  booktitle = ICCV,
  year = {2023},
  pages = {4172--4182},
}

@inproceedings{mae,
  author = {He, Kaiming and Chen, Xinlei and Xie, Saining and Li, Yanghao and Dollár, Piotr and Girshick, Ross},
  title = {Masked Autoencoders Are Scalable Vision Learners},
  booktitle = CVPR,
  year = {2022},
  pages = {15979--15988},
}

@inproceedings{videomae,
  title={{VideoMAE}: Masked autoencoders are data-efficient learners for self-supervised video pre-training},
  author={Tong, Zhan and Song, Yibing and Wang, Jue and Wang, Limin},
  booktitle=NIPS,
  volume={35},
  pages={10078--10093},
  year={2022}
}

@inproceedings{dino,
  author = {Caron, Mathilde and Touvron, Hugo and Misra, Ishan and J{\'e}gou, Herv{\'e} and Mairal, Julien and Bojanowski, Piotr and Joulin, Armand},
  title = {Emerging Properties in Self-Supervised Vision Transformers},
  booktitle = ICCV,
  year = {2021},
  pages = {9630--9640}
}

@inproceedings{nerf,
  author = {Mildenhall, Ben and Srinivasan, Pratul P. and Tancik, Matthew and Barron, Jonathan T. and Ramamoorthi, Ravi and Ng, Ren},
  title = {{NeRF}: Representing scenes as neural radiance fields for view synthesis},
  booktitle = ECCV,
  year = {2020},
  pages = {405--421},
}

@article{3dgs,
  author = {Kerbl, Bernhard and Kopanas, Georgios and Leimkuehler, Thomas and Drettakis, George},
  title = {{3D Gaussian Splatting} for Real-Time Radiance Field Rendering},
  journal = TOG,
  volume = {42},
  number = {4},
  year = {2023},
}

@inproceedings{colmap,
  author = {Sch\"{o}nberger, Johannes Lutz and Frahm, Jan-Michael},
  title = {Structure-from-Motion Revisited},
  booktitle = CVPR,
  year = {2016},
  pages={4104--4113},
}

@inproceedings{byol,
  title={Bootstrap your own latent: A new approach to self-supervised learning},
  author={Grill, Jean-Bastien and Strub, Florian and Altch{\'e}, Florent and Tallec, Corentin and Richemond, Pierre H. and Buchatskaya, Elena and Doersch, Carl and Pires, Bernardo Avila and Guo, Zhaohan Daniel and Azar, Mohammad Gheshlaghi and Piot, Bilal and Kavukcuoglu, Koray and Munos, R{\'e}mi and Valko, Michal},
  booktitle=NIPS,
  volume={33},
  pages={21271--21284},
  year={2020}
}

@article{cem,
  author = {Rubinstein, Reuven},
  title = {The Cross-Entropy Method for Combinatorial and Continuous Optimization},
  journal = {Method. Comput. Appl. Prob.},
  volume = {1},
  number = {2},
  year = {1999},
  pages = {127--190},
}

@inproceedings{motionctrl,
  author = {Wang, Zhouxia and Yuan, Ziyang and Wang, Xintao and Li, Yaowei and Chen, Tianshui and Xia, Menghan and Luo, Ping and Shan, Ying},
  title = {{MotionCtrl}: A Unified and Flexible Motion Controller for Video Generation},
  booktitle = SIG_CONF,
  year = {2024},
}

@article{ssim,
  author = {Zhou Wang and Bovik, Alan C. and Sheikh, Hamid R. and Simoncelli, Eero P.},
  title = {Image quality assessment: From error visibility to structural similarity},
  journal = TIP,
  volume = {13},
  number = {4},
  year = {2004},
  pages = {600--612}
}

@inproceedings{lpips,
  author = {Zhang, Richard and Isola, Phillip and Efros, Alexei A. and Shechtman, Eli and Wang, Oliver},
  title = {The Unreasonable Effectiveness of Deep Features as a Perceptual Metric},
  booktitle = CVPR,
  year = {2018},
  pages = {586--595},
}

@inproceedings{kid,
author = {Mikolaj Binkowski and Danica J. Sutherland and Michael Arbel and Arthur Gretton},
title = {Demystifying {MMD} GANs},
booktitle = ICLR,
year = {2018},
}

@inproceedings{si-log,
    author = {Eigen, David and Puhrsch, Christian and Fergus, Rob},
    title = {Depth map prediction from a single image using a multi-scale deep network},
    year = {2014},
    booktitle = NIPS,
    pages = {2366--2374},
}

@inproceedings{wildrgbd,
  author = {Xia, Hongchi and Fu, Yang and Liu, Sifei and Wang, Xiaolong},
  title = {{RGBD Objects in the Wild}: Scaling Real-World {3D} Object Learning from {RGB-D} Videos},
  booktitle = CVPR,
  year = {2024},
  pages = {22378--22389}
}

@inproceedings{genie,
  author = {Bruce, Jake and Dennis, Michael and Edwards, Ashley and Parker-Holder, Jack and Shi, Yuge (Jimmy) and Hughes, Edward and Lai, Matthew and Mavalankar, Aditi and Steigerwald, Richie and Apps, Chris and Aytar, Yusuf and Bechtle, Sarah and Behbahani, Feryal and Chan, Stephanie and Heess, Nicolas and Gonzalez, Lucy and Osindero, Simon and Ozair, Sherjil and Reed, Scott and Zhang, Jingwei and Zolna, Konrad and Clune, Jeff and De Freitas, Nando and Singh, Satinder and Rockt{\"a}schel, Tim},
  title = {Genie: Generative interactive environments},
  booktitle = ICML,
  year = {2024},
  pages = {4603--4623}
}

@inproceedings{drivedreamer,
  author = {Wang, Xiaofeng and Zhu, Zheng and Huang, Guan and Chen, Xinze and Zhu, Jiagang and Lu, Jiwen},
  title = {{DriveDreamer}: Towards real-world-drive world models for autonomous driving},
  booktitle = ECCV,
  year = {2024},
  pages = {55--72}
}

@article{pan,
  author = {Jiannan Xiang and Yi Gu and Zihan Liu and Zeyu Feng and Qiyue Gao and Yiyan Hu and Benhao Huang and Guangyi Liu and Yichi Yang and Kun Zhou and Davit Abrahamyan and Arif Ahmad and Ganesh Bannur and Junrong Chen and Kimi Chen and Mingkai Deng and Ruobing Han and Xinqi Huang and Haoqiang Kang and Zheqi Liu and Enze Ma and Hector Ren and Yashowardhan Shinde and Rohan Shingre and Ramsundar Tanikella and Kaiming Tao and Dequan Yang and Xinle Yu and Cong Zeng and Binglin Zhou and Zhengzhong Liu and Zhiting Hu and Eric P. Xing},
  title = {{PAN}: A world model for general, interactable, and long-horizon world simulation},
  journal = {arXiv preprint arXiv:2511.09057},
  year = {2025},
}

@article{lecun2022,
  author = {Yann LeCun},
  title = {A Path Towards Autonomous Machine Intelligence},
  year = {2022},
  journal={OpenReview}
}

@inproceedings{ijepa,
  author = {Assran, Mahmoud and Duval, Quentin and Misra, Ishan and Bojanowski, Piotr and Vincent, Pascal and Rabbat, Michael and LeCun, Yann and Ballas, Nicolas},
  title = {Self-Supervised Learning from Images with a Joint-Embedding Predictive Architecture},
  booktitle = CVPR,
  year = {2023},
  pages = {15619--15629}
}

@article{vjepa,
    title={Revisiting Feature Prediction for Learning Visual Representations from Video},
    author={Adrien Bardes and Quentin Garrido and Jean Ponce and Xinlei Chen and Michael Rabbat and Yann LeCun and Mido Assran and Nicolas Ballas},
    journal=TMLR,
    issn={2835-8856},
    year={2024},
}

@article{vjepa2,
  author = {Assran, Mahmoud and Bardes, Adrien and Fan, David and Garrido, Quentin and Howes, Russell and
Komeili, Mojtaba and Muckley, Matthew and Rizvi, Ammar and Roberts, Claire and Sinha, Koustuv and Zholus, Artem and
Arnaud, Sergio and Gejji, Abha and Martin, Ada and Robert Hogan, François and Dugas, Daniel and
Bojanowski, Piotr and Khalidov, Vasil and Labatut, Patrick and Massa, Francisco and Szafraniec, Marc and
Krishnakumar, Kapil and Li, Yong and Ma, Xiaodong and Chandar, Sarath and Meier, Franziska and LeCun, Yann and
Rabbat, Michael and Ballas, Nicolas},
  title = {{V-JEPA2}: Self-supervised video models enable understanding, prediction and planning},
  journal = {arXiv preprint arXiv:2506.09985},
  year = {2025},
}

@inproceedings{vjepa21,
  author = {Mur-Labadia, Lorenzo and Muckley, Matthew and Bar, Amir and Assran, Mahmoud and
    Sinha, Koustuv and Rabbat, Michael and LeCun, Yann and Ballas, Nicolas and Bardes, Adrien},
  title = {{V-JEPA2.1}: Unlocking Dense Features in Video Self-Supervised Learning},
  booktitle = ECCV,
  year = {2026},
  pages = {671--689}
}

@article{lejepa,
  author = {Balestriero, Randall and LeCun, Yann},
  title = {{LeJEPA}: Provable and scalable self-supervised learning without the heuristics},
  journal = {arXiv preprint arXiv:2511.08544},
  year = {2025},
}

@inproceedings{egoagent,
  author = {Chen, Lu and Wang, Yizhou and Tang, Shixiang and Ma, Qianhong and He, Tong and Ouyang, Wanli and Zhou, Xiaowei and Bao, Hujun and Peng, Sida},
  title = {{EgoAgent}: A joint predictive agent model in egocentric worlds},
  booktitle = ICCV,
  year = {2025},
  pages = {6970--6980}
}

@inproceedings{leworldmodel,
  title={{LeWorldModel}: Stable end-to-end joint-embedding predictive architecture from pixels},
  author={Maes, Lucas and Lidec, Quentin Le and Scieur, Damien and LeCun, Yann and Balestriero, Randall},
  booktitle=NIPS,
  year={2026}
}

@article{epp-pulley,
  title={A test for normality based on the empirical characteristic function},
  author={Thomas W. Epps and Lawrence B. Pulley},
  journal={Biometrika},
  year={1983},
  volume={70},
  number={3},
  pages={723--726}
}

@inproceedings{temporal_straightening,
  author = {Wang, Ying and Bounou, Oumayma and Zhou, Gaoyue and Balestriero, Randall and Rudner, Tim G.J. and LeCun, Yann and Ren, Mengye},
  title = {Temporal Straightening for Latent Planning},
  booktitle = ICML,
  year = {2026},
}

@article{skyjepa,
  author = {Rao, Pratyaksh and Zhang, Wancong and Balestriero, Randall and LeCun, Yann and Loianno, Giuseppe},
  title = {{SkyJEPA}: Learning long-horizon world models for zero-shot sim-to-real control of quadrotors},
  journal = {arXiv preprint arXiv:2606.23444},
  year = {2026},
}

@inproceedings{causal-jepa,
  author = {Nam, Heejeong and Lidec, Quentin Le and Maes, Lucas and LeCun, Yann and Balestriero, Randall},
  title = {{Causal-JEPA}: Learning World Models through Object-Level Latent Masking},
  booktitle = ICML,
  year = {2026},
}

@article{delta-jepa,
  author = {Zhenghao Zhang and Yuanxiang Wang and Zhenyu Guan and Yujia Yang and Bingkang Shi and Tianyu Zong and Hongzhu Yi and Guoqing Chao and Xing Chen and Tiankun Yang and Chen Bao and Tao Yu and Jingjing Zhou and Jungang Xu},
  title = {{Delta-JEPA}: Learning Action-Sensitive World Models via Latent Difference Decoding},
  journal = {arXiv preprint arXiv:2606.31232},
  year = {2026},
}

@article{sub-jepa,
  author = {Zhao, Kai and Nie, Dongliang and Lin, Yuchen and Luo, Zhehan and Gu, Yixiao and Fan, Deng-Ping and Zeng, Dan},
  title = {{Sub-JEPA}: Subspace Gaussian Regularization for Stable End-to-End World Models},
  journal = {arXiv preprint arXiv:2605.09241},
  year = {2026},
}

@inproceedings{recon-vs-jepa,
  title={Reconstruction or Semantics? {What} Makes a Latent Space Useful for Robotic World Models},
  author={Nilaksh and Saurav Jha and Arte Zholus and Sarath Chandar},
  booktitle=NIPS,
  year={2026},
}

@inproceedings{rig3r,
  author = {Li, Samuel and Kachana, Pujith and Chidananda, Prajwal and Nair, Saurabh and Furukawa, Yasutaka and Brown, Matthew},
  title = {{Rig3r}: Rig-aware conditioning for learned {3D} reconstruction},
  booktitle = NIPS,
  year = {2025},
  pages = {24139--24163}
}

@inproceedings{reloc3r,
  author = {Dong, Siyan and Wang, Shuzhe and Liu, Shaohui and Cai, Lulu and Fan, Qingnan and Kannala, Juho and Yang, Yanchao},
  title = {{Reloc3r}: Large-Scale Training of Relative Camera Pose Regression for Generalizable, Fast, and Accurate Visual Localization},
  booktitle = CVPR,
  year = {2025},
  pages={16739--16752},
}

@inproceedings{alligat0r,
  author = {Loiseau, Thibaut and Bourmaud, Guillaume and Lepetit, Vincent},
  title = {{Alligat0r}: Pre-training through covisibility segmentation for relative camera pose regression},
  booktitle = NIPS,
  year = {2026},
}

@inproceedings{vggt,
  author = {Wang, Jianyuan and Chen, Minghao and Karaev, Nikita and Vedaldi, Andrea and Rupprecht, Christian and Novotny, David},
  title = {{VGGT}: Visual Geometry Grounded Transformer},
  booktitle = CVPR,
  year = {2025},
  pages = {5294--5306}
}

@inproceedings{dust3r,
  author = {Wang, Shuzhe and Leroy, Vincent and Cabon, Yohann and Chidlovskii, Boris and Revaud, Jérôme},
  title = {{DUSt3R}: Geometric {3D} Vision Made Easy},
  booktitle = CVPR,
  year = {2024},
  pages = {20697--20709}
}

@inproceedings{mast3r,
  author = {Leroy, Vincent and Cabon, Yohann and Revaud, Jérôme},
  title = {Grounding Image Matching in {3D} with {MASt3R}},
  booktitle = ECCV,
  year = {2024},
  pages = {71--91}
}

@inproceedings{vggtomega,
  author = {Wang, Jianyuan and Chen, Minghao and Zhang, Shangzhan and Karaev, Nikita and Sch\"onberger, Johannes and Labatut, Patrick and Bojanowski, Piotr and Novotny, David and Vedaldi, Andrea and Rupprecht, Christian},
  title = {{VGGT}-{$\Omega$}},
  booktitle = CVPR,
  year = {2026},
  pages = {21486--21499}
}

@inproceedings{cut3r,
  author = {Wang, Qianqian and Zhang, Yifei and Holynski, Aleksander and Efros, Alexei A. and Kanazawa, Angjoo},
  title = {Continuous {3D} Perception Model with Persistent State},
  booktitle = CVPR,
  year = {2025},
  pages = {10510--10522}
}

@inproceedings{depthanything3,
 author = {Lin, Haotong and Chen, Sili and Liew, Jun Hao and Chen, Donny Y. and Li, Zhenyu and Zhao, Yang and Peng, Sida and Guo, Hengkai and Zhou, Xiaowei and Shi, Guang and Feng, Jiashi and Kang, Bingyi},
 title = {{Depth Anything 3}: Recovering the Visual Space from Any Views},
 booktitle = ICLR,
 year = {2026}
}

@inproceedings{mvsplat,
  author = {Chen, Yuedong and Xu, Haofei and Zheng, Chuanxia and Zhuang, Bohan and Pollefeys, Marc and Geiger, Andreas and Cham, Tat-Jen and Cai, Jianfei},
  title = {{MVSplat}: Efficient {3D} Gaussian Splatting from Sparse Multi-view Images},
  booktitle = ECCV,
  year = {2024},
  pages = {370--386}
}

@inproceedings{pixelsplat,
  author = {Charatan, David and Li, Sizhe Lester and Tagliasacchi, Andrea and Sitzmann, Vincent},
  title = {{PixelSplat}: {3D} Gaussian Splats from Image Pairs for Scalable Generalizable {3D} Reconstruction},
  booktitle = CVPR,
  year = {2024},
  pages = {19457--19467}
}

@inproceedings{latentsplat,
  author = {Wewer, Christopher and Raj, Kevin and Ilg, Eddy and Schiele, Bernt and Lenssen, Jan Eric},
  title = {{LatentSplat}: Autoencoding Variational Gaussians for Fast Generalizable {3D} Reconstruction},
  booktitle = ECCV,
  year = {2024},
  pages = {456--473},
}

@inproceedings{mapanything,
  author = {Keetha, Nikhil and Müller, Norman and Schönberger, Johannes and Porzi, Lorenzo and Zhang, Yuchen and Fischer, Tobias and Knapitsch, Arno and Zauss, Duncan and Weber, Ethan and Antunes, Nelson and Luiten, Jonathon and Lopez-Antequera, Manuel and Bulò, Samuel Rota and Richardt, Christian and Ramanan, Deva and Scherer, Sebastian and Kontschieder, Peter},
  title = {{MapAnything}: Universal Feed-Forward Metric {3D} Reconstruction},
  booktitle = C3DV,
  year = {2026},
  pages = {499--509}
}

@inproceedings{
    lvsm,
    title={{LVSM}: A Large View Synthesis Model with Minimal {3D} Inductive Bias},
    author={Haian Jin and Hanwen Jiang and Hao Tan and Kai Zhang and Sai Bi and Tianyuan Zhang and Fujun Luan and Noah Snavely and Zexiang Xu},
    booktitle=ICLR,
    year={2025},
}

@inproceedings{flash3d,
  title={{Flash3D}: Feed-forward generalisable {3D} scene reconstruction from a single image},
  author={Szymanowicz, Stanislaw and Insafutdinov, Eldar and Zheng, Chuanxia and Campbell, Dylan and Henriques, Joao F. and Rupprecht, Christian and Vedaldi, Andrea},
  booktitle=C3DV,
  year={2025},
  pages={670-681},
}

@inproceedings{navigationalworldmodel,
  author = {Bar, Amir and Zhou, Gaoyue and Tran, Danny and Darrell, Trevor and LeCun, Yann},
  title = {Navigation world models},
  booktitle = CVPR,
  year = {2025},
  pages = {15791--15801}
}

@article{terra,
  author = {Huang, Yuanhui and Chen, Weiliang and Zheng, Wenzhao and Tao, Xin and Wan, Pengfei and Zhou, Jie and Lu, Jiwen},
  title = {{Terra}: Explorable native {3D} world model with point latents},
  journal = {arXiv preprint arXiv:2510.14977},
  year = {2025},
}

@inproceedings{lyra,
  author = {Sherwin Bahmani and Tianchang Shen and Jiawei Ren and Jiahui Huang and Yifeng Jiang and Haithem Turki and Andrea Tagliasacchi and David B. Lindell and Zan Gojcic and Sanja Fidler and Huan Ling and Jun Gao and Xuanchi Ren},
  title = {{Lyra}: Generative {3D} scene reconstruction via video diffusion model self-distillation},
  booktitle = ICLR,
  year = {2026},
}

@inproceedings{reconfusion,
  author = {Wu, Rundi and Mildenhall, Ben and Henzler, Philipp and Park, Keunhong and Gao, Ruiqi and Watson, Daniel and Srinivasan, Pratul P. and Verbin, Dor and Barron, Jonathan T. and Poole, Ben and Holynski, Aleksander},
  title = {{ReconFusion}: {3D} Reconstruction with Diffusion Priors},
  booktitle = CVPR,
  year = {2024},
  pages = {21551--21561}
}

@inproceedings{stable-virtual-camera,
  author = {Zhou, Jensen and Gao, Hang and Voleti, Vikram and Vasishta, Aaryaman and Yao, Chun-Han and Boss, Mark and Torr, Philip and Rupprecht, Christian and Jampani, Varun},
  title = {Stable Virtual Camera: Generative View Synthesis with Diffusion Models},
  booktitle = ICCV,
  year = {2025},
  pages = {12405--12414}
}

@inproceedings{bolt3d,
  author = {Szymanowicz, Stanislaw and Zhang, Jason Y. and Srinivasan, Pratul and Gao, Ruiqi and Brussee, Arthur and Holynski, Aleksander and Martin-Brualla, Ricardo and Barron, Jonathan T. and Henzler, Philipp},
  title = {{Bolt3D}: Generating {3D} Scenes in Seconds},
  booktitle = ICCV,
  year = {2025},
  pages = {24846--24857}
}

@article{viewcrafter,
  author={Yu, Wangbo and Xing, Jinbo and Yuan, Li and Hu, Wenbo and Li, Xiaoyu and Huang, Zhipeng and Gao, Xiangjun and Wong, Tien-Tsin and Shan, Ying and Tian, Yonghong},
  journal=PAMI, 
  title={{ViewCrafter}: Taming Video Diffusion Models for High-fidelity Novel View Synthesis}, 
  year={2026},
  volume={48},
  number={12},
  pages={16286--16303},
}

@inproceedings{depthsplat,
      title   = {{DepthSplat}: Connecting Gaussian Splatting and Depth},
      author  = {Xu, Haofei and Peng, Songyou and Wang, Fangjinhua and Blum, Hermann and Barath, Daniel and Geiger, Andreas and Pollefeys, Marc},
      booktitle=CVPR,
      year={2025},
      pages={16453--16463}
    }

@inproceedings{cat3d,
  author = {Gao, Ruiqi and Holynski, Aleksander and Henzler, Philipp and Brussee, Arthur and Martin-Brualla, Ricardo and Srinivasan, Pratul and Barron, Jonathan T. and Poole, Ben},
  title = {{CAT3D}: Create anything in {3D} with multi-view diffusion models},
  booktitle = NIPS,
  year = {2024},
  pages = {75468--75494},
}

@inproceedings{gen3c,
  author = {Ren, Xuanchi and Shen, Tianchang and Huang, Jiahui and Ling, Huan and Lu, Yifan and Nimier-David, Merlin and M{\"u}ller, Thomas and Keller, Alexander and Fidler, Sanja and Gao, Jun},
  title = {{GEN3C}: {3D}-informed world-consistent video generation with precise camera control},
  booktitle = CVPR,
  year = {2025},
  pages = { 6121--6132},
}

@article{rcdm,
    title={High Fidelity Visualization of What Your Self-Supervised Representation Knows About},
    author={Florian Bordes and Randall Balestriero and Pascal Vincent},
    journal=TMLR,
    year={2022},
    note={}
}

@inproceedings{luchetti2026nef,
  title={{NEF}: Neural Error Fields for Follow-up Training with Fewer Rays.},
  author={Luchetti, Alessandro and Ito, Kenta and Schmalstieg, Dieter and Kalkofen, Denis and Mori, Shohei},
  booktitle={VISAPP},
  pages={701--708},
  year={2026}
}

@inproceedings{hatano2024multimodal,
  title={Multimodal cross-domain few-shot learning for egocentric action recognition},
  author={Hatano, Masashi and Hachiuma, Ryo and Fujii, Ryo and Saito, Hideo},
  booktitle=ECCV,
  pages={182--199},
  year={2024},
}

@inproceedings{dinov3,
  title={{DINOv3}},
  author={Sim{\'e}oni, Oriane and Vo, Huy V. and Seitzer, Maximilian and Baldassarre, Federico and Oquab, Maxime and Jose, Cijo and Khalidov, Vasil and Szafraniec, Marc and Yi, Seungeun and Ramamonjisoa, Micha{\"e}l and Massa, Francisco and Haziza, Daniel and Wehrstedt, Luca and Wang, Jianyuan and Darcet, Timoth{\'e}e and Moutakanni, Th{\'e}o and Sentana, Leonel and Roberts, Claire and Vedaldi, Andrea and Tolan, Jamie and Brandt, John and Couprie, Camille and Mairal, Julien and J{\'e}gou, Herv{\'e} and Labatut, Patrick and Bojanowski, Piotr},
  year={2026},
  booktitle=NIPS
}

@inproceedings{6drot,
  title={On the continuity of rotation representations in neural networks},
  author={Zhou, Yi and Barnes, Connelly and Lu, Jingwan and Yang, Jimei and Li, Hao},
  booktitle=CVPR,
  pages={5738--5746},
  year={2019},
}

@article{taming3dgs,
    author = {Mallick, Saswat Subhajyoti and Goel, Rahul and Kerbl, Bernhard and Steinberger, Markus and Carrasco, Francisco Vicente and De La Torre, Fernando},
    title = {{Taming 3DGS}: High-Quality Radiance Fields with Limited Resources},
    year = {2024},
    journal = SIGA_CONF,
    articleno = {2},
    numpages = {11},
    series = {SA '24}
}

@article{instantngp,
    author = {Thomas M\"uller and Alex Evans and Christoph Schied and Alexander Keller},
    title = {Instant Neural Graphics Primitives with a Multiresolution Hash Encoding},
    journal = TOG,
    year = {2022},
    volume = {41},
    number = {4},
}


%% file: supp.bib
@String(NIPS  = {NeurIPS})
